\pdfoutput=1
\documentclass[10pt,twocolumn,letterpaper]{article}
\usepackage[pagenumbers]{cvpr}
\usepackage[utf8]{inputenc}
\usepackage[T1]{fontenc}
\usepackage{amsfonts}
\usepackage{multirow,makecell,array,tabularx}
\usepackage{algorithm,algpseudocode}
\usepackage{microtype}
\usepackage{siunitx}
\usepackage{colortbl}
\usepackage{placeins}
\usepackage{needspace}
\usepackage{pgfplots}
\pgfplotsset{compat=1.18}
\definecolor{drsamD}{RGB}{58,110,180}
\definecolor{drsamT}{RGB}{230,120,50}
\definecolor{referencetext}{gray}{0.5}
\definecolor{cvprblue}{rgb}{0.21,0.49,0.74}
\usepackage[breaklinks,colorlinks,allcolors=cvprblue]{hyperref}
\hypersetup{
  pdftitle={Dr. SAM3: Towards Generalizable Text-Prompted 3D Medical Segmentation},
  pdfauthor={Sangwoo Youn, Xiaoke Huang, Joonhyuk Seo, Fei Xia, Alvaro A. Cardenas, Yuyin Zhou},
  pdfsubject={},
  pdfkeywords={SAM3, medical image segmentation, text prompting, 3D segmentation}
}
\ifdefined\pdfminorversion
\fi
\newcommand{\ours}{Dr.~SAM3}
\newcommand{\oursD}{Dr.~SAM3-D}
\newcommand{\oursT}{Dr.~SAM3-T}

\newcommand{\refcell}[1]{\textcolor{referencetext}{#1}}
\renewcommand{\topfraction}{0.65}
\renewcommand{\dbltopfraction}{0.9}

\renewcommand{\floatpagefraction}{0.8}
\renewcommand{\dblfloatpagefraction}{0.8}

\title{Dr.~SAM3: Towards Generalizable \\Text-Prompted 3D Medical Segmentation}
\author{%
Sangwoo Youn$^{1,2}$ \quad Xiaoke Huang$^{1}$ \quad Joonhyuk Seo$^{3}$ \\
Fei Xia$^{3}$ \quad Alvaro A. Cardenas$^{1}$ \quad Yuyin Zhou$^{1}$ \\[0.4em]
$^{1}$University of California, Santa Cruz \quad $^{2}$KAIST \quad $^{3}$University of California, Irvine \\[0.4em]
\small Project page: \url{https://ucsc-vlaa.github.io/Dr.SAM3}
}

\begin{document}
\twocolumn[{%
\renewcommand\twocolumn[1][]{#1}%
\maketitle
\begin{center}
\centering
\captionsetup{type=figure}
\includegraphics[width=\linewidth]{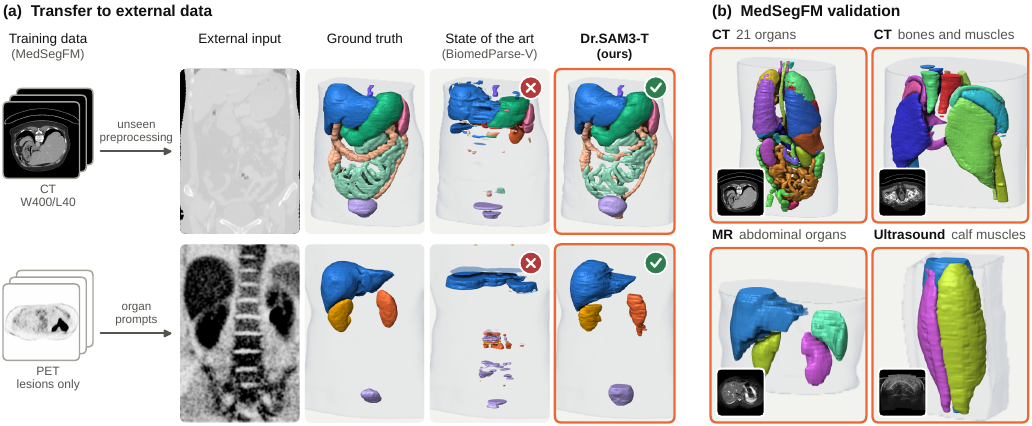}
\captionof{figure}{\textbf{\ours{} stays accurate under distribution shift.} (a) Transfer to external data without fine-tuning. Top: an abdominal CT scan whose intensity conversion differs from the soft-tissue window (W400/L40) used in training. Bottom: a PET scan prompted with organ names, whereas MedSegFM labels only lesions in PET. The state-of-the-art baseline BiomedParse-V, adapted on the same data, misses or fragments most organs, whereas \oursT{} (with mask propagation) stays close to the ground truth. (b) \oursT{} on MedSegFM validation volumes of three trained modalities (insets: an input slice). Masks are shown as 3D renderings; colors denote structures.}
\label{fig:teaser}
\end{center}%
}]
\begin{abstract}
Text-prompted medical segmentation offers a simple interface: name a target and obtain its mask. However, even strong benchmark accuracy does not guarantee transfer: existing models, including medical adaptations of SAM3, degrade on external datasets or when computed tomography (CT) scans are preprocessed differently. We introduce \ours{}, which adapts SAM3 to medical volumes by changing only its training and inference, not its architecture: training is rebalanced toward under-represented modalities and rare targets, and the model segments each slice independently or adds mask propagation between slices. On MedSegFM, the public five-modality benchmark used for training, the slice-wise model leads the evaluated models using public medical training data, with 77.8 mean semantic Dice and 40.5 mean instance F1. Without further fine-tuning, it attains the highest Dice among all evaluated text-prompted models on external CT and magnetic resonance datasets, and it segments organs in positron emission tomography, where training provides labels only for lesions, far more accurately than every baseline. Its accuracy changes by only 2.1 Dice points across three CT intensity conversions, whereas baselines adapted on the same data lose up to 37.0.
\end{abstract}

\section{Introduction}
\label{sec:introduction}
Text-prompted segmentation offers a simple way to analyze a medical volume: name a target and obtain its mask. A useful model should transfer to new imaging collections without new segmentation labels, fine-tuning, or boxes and clicks. This raises a practical question: \emph{how can we build a text-prompted model that transfers to new medical datasets?}

Recent text-prompted models cover many targets and imaging modalities~\citep{xin2025text3dsam,zhao2025biomedparsev,jiang2026medicalsam3}. High benchmark scores, however, do not imply good performance on new data: external studies report large gaps~\citep{zhang2026universality}, and recent models such as Medal-S and BiomedParse-V lose much of their accuracy when only the computed tomography (CT) intensity conversion changes (Section~\ref{sec:analysis}).

SAM3~\citep{carion2026sam3} combines a text-prompted detector with a tracker that propagates masks between video frames (Figure~\ref{fig:method-overview}). Its image features already partly group the same organ across CT, magnetic resonance (MR), and positron emission tomography (PET), making it a natural starting point for medical adaptation, although without medical training it segments few medical targets (Section~\ref{sec:external}). Existing SAM3-based medical models~\citep{liu2025medsam3,jiang2026medicalsam3}, however, transfer poorly: they remain far below the strongest models on external datasets, and on external CT even below SAM3 without medical training (Table~\ref{tab:external}). Medical fine-tuning of SAM3 therefore does not by itself ensure transfer.

Adapting SAM3 to medical volumes raises four issues: common modalities dominate training, rare targets occur in few volumes, random video strides skip slices that contain small structures, and propagating one mask per prompt lets different prompts claim the same voxels. \textbf{\ours{}} addresses each while keeping SAM3's architecture. Trained on the public pool of MedSegFM~\citep{ma2025biomedsegfm}, a CVPR 2025 challenge benchmark of 75 datasets across five modalities, it balances modalities, samples more slices from volumes with rare targets, and trains the tracker on adjacent slices; at inference, coronal and sagittal passes of the same axially trained model vote~\citep{zhou2017fcnvoting} on voxels claimed by more than one prompt. We call the two inference modes \oursD{} (slice-wise detection) and \oursT{} (detection with mask propagation); both need only a scan and a class-name prompt.

Without target-dataset fine-tuning, \ours{} transfers to new datasets. The detector attains the highest Dice among all evaluated text-prompted models on RAOS-Real CT~\citep{luo2024raos} and LiQA MR~\citep{liu2025liqa} (Table~\ref{tab:external}); on RAOS-Real it gains 4.4 Dice points over BiomedParse-V, which adds pretraining on non-public medical data and leads mean semantic Dice on MedSegFM. Transfer also extends to organs in PET, where MedSegFM labels only lesions: on QUADRA-HC~\citep{gutschmayer2025quadra}, both modes reach about 45 mean Dice across four organs, versus 9.8 for the strongest baseline, measured against organ masks generated automatically from the paired CT scans (Figure~\ref{fig:teaser}a, bottom).

\ours{} is also robust to how CT is preprocessed. Across three common CT intensity conversions, the detector's accuracy changes by only 2.1 Dice points, whereas BiomedParse-V, Medal-S, and Text3DSAM, all adapted on the same MedSegFM pool, lose 17.9 to 37.0 (Table~\ref{tab:raos-conversions}).

On the official MedSegFM validation set (Figure~\ref{fig:teaser}b), the detector has the highest mean instance F1 (40.5) among all evaluated models and the highest mean semantic Dice (77.8) among models using public medical training data (Table~\ref{tab:main}). Its adaptation takes 160 GPU-hours, more than ten times fewer than for the MedSegFM fine-tuning of Medal-S and BiomedParse-V (Figure~\ref{fig:cost}a).

Our contributions are as follows:
\begin{itemize}
\item \textbf{A simple medical adaptation of SAM3.} Changing only how SAM3 is trained and run, not its architecture, yields a text-prompted model for medical volumes (Section~\ref{sec:method}).
\item \textbf{Strong generalization and performance.} Without target-dataset fine-tuning, \ours{} transfers to external CT, MR, and PET data (Section~\ref{sec:external}) and leads models trained on public medical data on MedSegFM (Section~\ref{sec:main-results}).
\item \textbf{Robustness to CT intensity conversion.} \ours{} stays accurate across CT intensity conversions that cost baselines much of their accuracy (Section~\ref{sec:analysis}).
\end{itemize}

\section{Related Work}
\label{sec:related-work}
\paragraph{Text-prompted medical segmentation.}
Vision--language pretraining~\citep{radford2021clip} has motivated medical segmentation models that use text embeddings or descriptions of organs and tumors~\citep{liu2023clipdrivenuniversal,jiang2024zept}. BiomedParse and BiomedParse-V extend text-prompted segmentation across biomedical modalities and volumes~\citep{zhao2025biomedparse,zhao2025biomedparsev}. Text3DSAM, ESICA, and VoxTell also support text-prompted volumetric segmentation~\citep{xin2025text3dsam,xin2026esica,rokuss2025voxtell}. CAT combines anatomical and textual prompts~\citep{huang2024cat}, SAT is trained on SAT-DS with a medical terminology tree~\citep{zhao2025sat}, and Medal-S adds spatial self-refinement~\citep{shi2025medals}. MedSAM3 and Medical SAM3 adapt SAM3 to medical images~\citep{liu2025medsam3,jiang2026medicalsam3}; other work examines its failures with generic lesion prompts~\citep{xu2026sam3lesion} or uses LoRA and seed-mask propagation for oncologic imaging~\citep{makani2026oncoseg}. In our evaluation, the available SAM3-based medical models transfer poorly to external datasets (Section~\ref{sec:external}); we study how to sample modalities and rare-target volumes and how to order slices during adaptation.

\paragraph{Domain shift and external validation.}
Domain generalization methods make medical segmentation robust to scanner and intensity shifts with stacked or randomized appearance augmentations~\citep{zhang2020bigaug,ouyang2023causality}. For foundation models, a recent perspective reports a gap between benchmark and external performance, particularly on whole-body PET~\citep{zhang2026universality}. We therefore test fixed checkpoints and class-name prompts on separate collections, against models adapted on the same MedSegFM pool. 

\paragraph{Spatial prompts and specialists.}
SAM and SAM2 accept points, boxes, and masks~\citep{kirillov2023segment,ravi2025sam2}. MedSAM adapts this interface to medical images~\citep{ma2024medsam}; MedSAM2 and SAM-Med3D extend it to videos and volumes~\citep{ma2025medsam2,wang2025sammed3d}. SegVol and VISTA3D also use volumetric context~\citep{du2024segvol,he2025vista3d}. Empirical studies and 3D adapters examine the medical appearance and context gap~\citep{mazurowski2023sammedicalanalysis,huang2024sammedicalimages,gong2024threedsamadapter,chen2024masam}; a comparison on 16 3D datasets finds SAM3 more robust than SAM2 under click prompts~\citep{chakrabarty2025sam2sam3}. Spatial prompts support interactive correction and supply localization unavailable in our text-only evaluation. U-Net, V-Net, and the self-configuring nnU-Net established specialist pipelines~\citep{ronneberger2015unet,milletari2016vnet,isensee2021nnunet}, later extended with transformers and state-space models~\citep{chen2024transunet,hatamizadeh2022unetr,hatamizadeh2022swinunetr,ma2024umamba} and to many CT targets~\citep{wasserthal2023totalsegmentator}. Our study complements these specialists with a shared text-prompted model.

\section{Adapting SAM3 to Medical Volumes}
\label{sec:method}
\begin{figure}[!t]
\centering
\includegraphics[width=\linewidth,trim=0 183 0 0,clip]{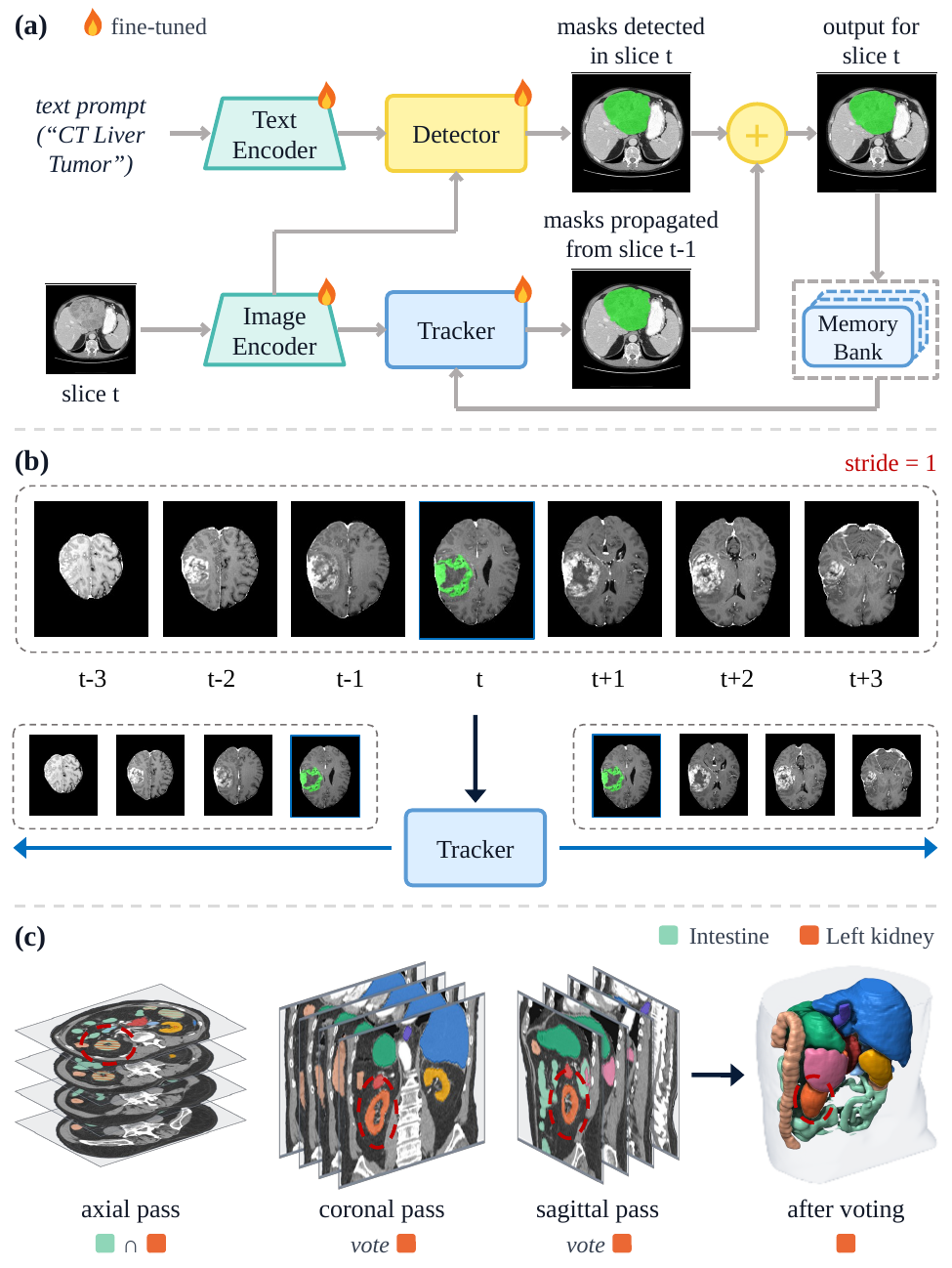}
\caption{\textbf{Overview of \ours{}.} (a) Pipeline; flames mark the modules fine-tuned from SAM3. \oursD{} uses the detector alone; \oursT{} adds masks propagated by the tracker. (b) Tracker adaptation on adjacent slices, from the center slice toward both ends.}
\label{fig:method-overview}
\end{figure}

We keep SAM3's architecture, start from its pretrained weights, and adapt detection first, then propagation (Figure~\ref{fig:method-overview}). Phase~1 fine-tunes the detector, image encoder, and text encoder on medical slices. Phase~2 freezes these pathways and fine-tunes tracker propagation modules on clips from volumes. MedSegFM has semantic classes, segmented as one mask per class, and instance classes such as lesions, segmented as separate objects. At inference, each class name is a separate prompt. \oursD{} applies the Phase~1 detector to each axial slice; \oursT{} runs SAM3's video inference from the center slice toward both ends, combining the detector's masks on each slice with masks that the Phase~2 tracker propagates from the previous slice (Figure~\ref{fig:method-overview}a). Voxels claimed by prompts of several semantic classes go to the highest-confidence one and, for \oursT{}, are then re-decided by cross-view label voting (Section~\ref{sec:method-voting}).

\subsection{Detector Adaptation}
\label{sec:method-prompt}
The training pool is imbalanced: CT supplies most slices, and rare targets are concentrated in few volumes. Phase~1 therefore changes how slices are sampled and prompted, through the five choices below (ablated in this order in Table~\ref{tab:detector-ablation}).

\paragraph{Modality-balanced volume caps.}
To keep large modalities from dominating training, we cap the number of slices sampled per volume. Let $g$ denote a source-volume group, $m(g)$ its modality, and $n_g$ its number of available slices. The base per-epoch slice budget is $\min(n_g,K_{m(g)})$. We choose the caps so that the per-modality slice budgets
\begin{equation}
 B_m=\sum_{g:m(g)=m}\min(n_g,K_m)
\end{equation}
are approximately equal across capped modalities under an epoch budget, using training-set counts and a minimum cap of four slices per volume. In the final recipe, $K_{\mathrm{CT}}=4$ and $K_{\mathrm{MR}}=7$; PET, ultrasound (US), and microscopy are uncapped. This reduces CT's share of sampled slices from 81.7\% to about 30\%. Appendix~\ref{app:sampling-algorithms} reports the resulting epoch mix.

\paragraph{Density-triggered patch split.}
SAM3's detector has a query capacity of $Q=200$, which dense instance slices can exceed. When any training slice of a modality--class pair contains more than $Q$ instances, we split each slice of that pair into quadrants, run the detector on each, and map the predictions back to the original coordinates before merging. Only vessels in microscopy trigger this rule in our training pool; the trigger is fixed from training annotations, not test-time density.

\paragraph{Modality-prefixed prompts.}
Because the same organ can look different across modalities, we prepend the imaging modality to each canonical anatomical name, for example \texttt{CT Liver} and \texttt{MR Liver}; the prefix also keeps such pairs distinct in the sampling frequency tables.

\paragraph{Volume-level repeat factor sampling.}
\label{sec:method-rfs}%
Rare medical classes are often concentrated in a few source volumes. To increase exposure to those scans and their surrounding anatomy, we move the repeat decision in repeat factor sampling (RFS)~\citep{gupta2019lvis} from images to source volumes, retaining slice-level class frequencies. For a modality-prefixed class $c=(m,y)$, where $y$ is the canonical class name, $f_c$ is the fraction of non-empty slices within modality $m$ containing $c$. Computing frequencies within each modality prevents a common CT label from suppressing its rare MR counterpart's repeat factor. If $\mathcal{C}_g$ is the set of classes occurring anywhere in volume $g$, we compute
\begin{equation}
\label{eq:volume-rfs}
\begin{aligned}
 r_c &= \max\!\left(1,\sqrt{t/f_c}\right),\\
 r_g &= \max\!\left(\{1\}\cup\{r_c:c\in\mathcal{C}_g\}\right),\\
 K_{\mathrm{eff}} &= \operatorname{round}_s\!\left(K_{m(g)}r_g\right),
\end{aligned}
\end{equation}
where $t$ is the frequency threshold and $\operatorname{round}_s$ denotes stochastic rounding. RFS is enabled for CT and MR groups, whose class imbalance is most severe; other modalities use the base budget.

For $K_{\mathrm{eff}}\leq n_g$, we sample $K_{\mathrm{eff}}$ slices without replacement. When $K_{\mathrm{eff}}>n_g$, \emph{capped} volume RFS takes each available slice once and truncates the remaining budget. \emph{Oversampled} volume RFS also draws slices with replacement from the same volume until the budget is filled. We use the latter with $t=0.01$. Algorithm~\ref{alg:rfs} in Appendix~\ref{app:rfs-algorithm} gives the procedure.

\paragraph{Ratio-triggered negative-slice cap.}
Slices without a target teach the detector when to return no mask, so we keep them but limit their share when it is high: if they exceed 20\% of a modality's slices, we cap their sampled fraction at 20\%. PET alone triggers the rule, with a raw fraction of 48.8\%; the other modalities retain their natural ratios.

\subsection{Tracker Adaptation}
\label{sec:method-volume-video}
Neighboring slices show the same anatomy along a spatial axis. Phase~2 trains the tracker to use this continuity through three changes to how clips are built, which we call volume-to-video adaptation.

\paragraph{Adjacent-slice sequencing.}
Training clips contain eight consecutive axial slices with stride one, rather than SAM3's default random temporal strides. Adjacent slices provide the closest available observations along the slice axis, reducing the chance of skipping the short range occupied by a small tumor or lesion.

\paragraph{Center-to-periphery sequencing.}
Scans are usually centered on the anatomy of interest, so we start propagation where targets are likely present: each volume is split at its center slice, and both halves run from the center outward, with random time-axis reversal disabled (Figure~\ref{fig:method-overview}b).

\paragraph{Masked short-clip padding.}
The default tracker dataloader skips sequences shorter than the required clip length. We instead retain short clips by duplicating the last valid slice and masking the padded entries out of both training losses and memory updates. This avoids discarding short target sequences merely because they contain fewer than eight valid slices.

\subsection{Cross-View Label Voting}
\label{sec:method-voting}
\oursT{} propagates one mask per prompt, so different prompts can claim the same voxels. Multi-planar methods combine axial, coronal, and sagittal views at every voxel, by fusing per-plane features or predictions~\citep{prasoon2013triplanar,mortazi2017multiplanar} or by majority voting~\citep{zhou2017fcnvoting}. We apply such voting only to the voxels claimed by more than one prompt (illustrated in Figure~\ref{fig:voting} of Appendix~\ref{app:voting}): we keep the axial masks and scores, a coronal and a sagittal pass each cast one vote, and ties follow the axial score. Both passes reuse the same weights, although training uses only axial slices. The rule uses no ground truth and no tuned threshold. We apply it to CT, MR, and PET volumes, and not to ultrasound, whose validation volumes are mostly 2D+t sequences. The two extra passes can run in parallel with the axial pass.

\begin{figure*}[t]
\centering
\includegraphics[width=\linewidth]{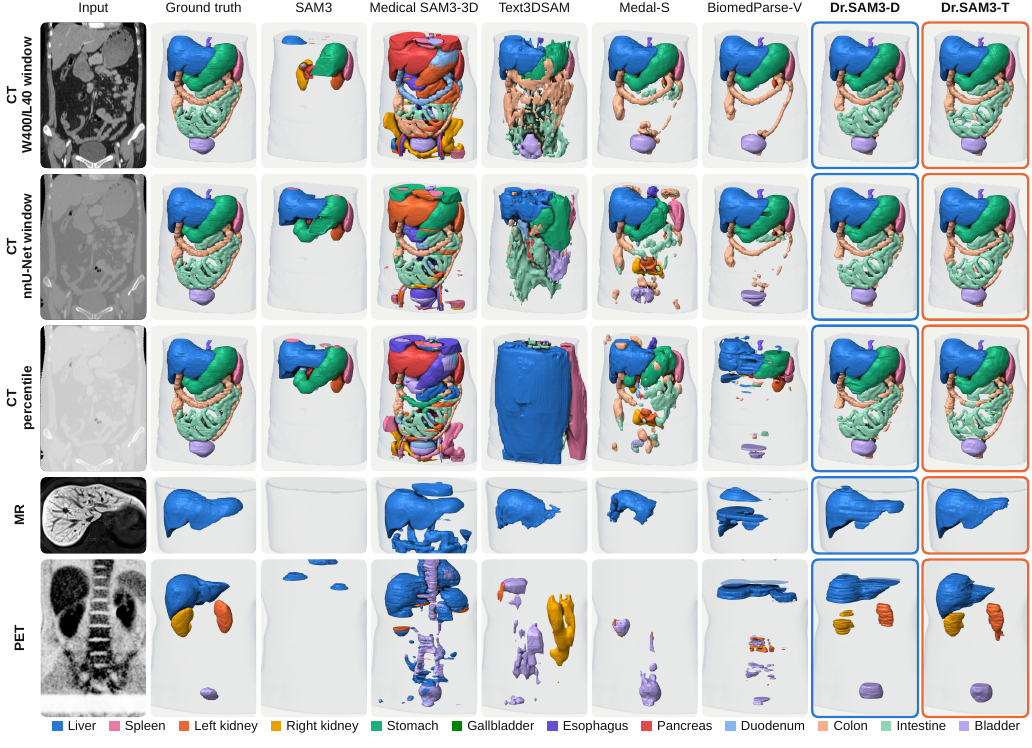}
\caption{\textbf{Qualitative comparisons on the three external datasets.} Rows 1--3: the same RAOS-Real CT scan under the W400/L40 window used in training, the nnU-Net clipping window, and a per-volume percentile conversion. Row 4: LiQA MR (liver). Row 5: QUADRA-HC PET (liver, kidneys, bladder). Panels are 3D views of the predicted masks seen from the front, with the body outline for context.}
\label{fig:qualitative-external}
\end{figure*}

\section{Experiments}
\label{sec:experiments}
\subsection{Experimental Setup}
\label{sec:implementation-details}
\paragraph{Training and data.}
We follow the detector-then-tracker schedule in Section~\ref{sec:method}, using the official MedSegFM training pool~\citep{ma2025biomedsegfm}: 75 source datasets, five modalities, and 257 modality-prefixed classes. We use organizer-provided preprocessing, including a soft-tissue window of width 400 and level 40 HU (W400/L40) for CT. Each phase runs for ten epochs on eight A100 GPUs. The official 3D validation set is not used for checkpoint selection. Appendix~\ref{app:training-details} provides training configurations and dataset counts.

\paragraph{Metrics.}
The MedSegFM validation set contains 1,457 semantic and 686 instance volumes. Following the official evaluator, semantic classes use the Dice similarity coefficient (DSC) and normalized surface Dice (NSD); instance classes use instance F1 and mean Dice over true-positive matched instances (DSC-TP). Each case is queried with all of its official class prompts, and only classes present in the ground truth are scored. The in-distribution summaries weight the displayed modalities equally.

\paragraph{Baselines.}
Text3DSAM, Medal-S, and BiomedParse-V were adapted on the same MedSegFM pool as \ours{}; Text3DSAM uses no further medical data, whereas Medal-S and BiomedParse-V add upstream medical pretraining on public and non-public (closed) data, respectively. The baselines differ from \ours{} in starting weights and architecture, so these comparisons evaluate trained systems; the ablations (Section~\ref{sec:detablation}) isolate our training choices under shared SAM3 initialization and data. We also compare with SAM3 without medical training, its medical adaptations MedSAM3 and Medical SAM3 (2D and 3D checkpoints), and VoxTell, CAT, SAT, and ESICA, using released checkpoints, released predictions, or reported results. Appendix~\ref{app:evaluation-details} details execution, prompt formats, and data exposure.

\subsection{Cross-Dataset Transfer}
\label{sec:external}
Table~\ref{tab:external} tests transfer to three datasets outside our MedSegFM training pool, with checkpoints and prompts fixed and no target-dataset fine-tuning: RAOS-Real~\citep{luo2024raos} (12 abdominal organs in 93 CT cases), LiQA~\citep{liu2025liqa} (liver in 30 MR volumes), and QUADRA-HC~\citep{gutschmayer2025quadra} (four organs in 96 PET scans from 48 subjects). All three modalities occur in training, but the only PET source in MedSegFM, autoPET~\citep{gatidis2022autopet}, labels lesions alone, so the PET organ--modality pairs are new. Since part of RAOS derives from WORD~\citep{luo2024raos,luo2022word}, a source of AbdomenAtlas~\citep{li2024abdomenatlas} in MedSegFM, the 93 RAOS-Real cases exclude all WORD-derived scans. PET reference masks are derived automatically from CT, so the PET results are exploratory.

\begin{table}[t]
\caption{\textbf{Cross-dataset evaluation without target-dataset fine-tuning.} Class-average DSC and NSD (2\,mm) in percent; bold and underline mark the best and second-best values per column. RAOS-Real uses the W400/L40 conversion of MedSegFM CT (Table~\ref{tab:raos-conversions} reports two further conversions).}
\label{tab:external}
\centering
\small
\setlength{\tabcolsep}{0.8pt}
\begin{tabular*}{\linewidth}{@{\extracolsep{\fill}}l*{6}{>{\centering\arraybackslash}p{26pt}}@{}}
\toprule
 & \multicolumn{2}{c}{\makecell{RAOS-Real\\CT: 12 organs}} & \multicolumn{2}{c}{\makecell{LiQA\\MR: liver}} & \multicolumn{2}{c}{\makecell{QUADRA-HC\\PET: 4 organs}} \\
\cmidrule(lr){2-3}\cmidrule(lr){4-5}\cmidrule(l){6-7}
Model & DSC & NSD & DSC & NSD & DSC & NSD \\
\midrule
SAM3 & 29.54 & 26.38 & 0.00 & 0.00 & 0.43 & 0.45 \\
Medical SAM3-2D & 3.65 & 3.92 & 2.43 & 2.21 & 0.47 & 0.26 \\
MedSAM3 & 23.81 & 18.30 & 59.87 & 41.51 & 3.59 & 1.34 \\
Medical SAM3-3D & 16.64 & 14.03 & 74.59 & 55.37 & 9.80 & 3.45 \\
Text3DSAM & 54.24 & 39.09 & 80.21 & 56.60 & 1.14 & 0.59 \\
Medal-S & 70.57 & 62.36 & 88.36 & 63.86 & 4.27 & 2.39 \\
BiomedParse-V & 74.52 & 69.47 & \underline{92.19} & \textbf{79.86} & 4.29 & 2.68 \\
\midrule
\oursD{} & \textbf{78.92} & \textbf{72.12} & \textbf{93.07} & 76.50 & \textbf{45.33} & \textbf{28.21} \\
\oursT{} & \underline{77.01} & \underline{71.50} & 91.04 & \underline{76.69} & \underline{44.95} & \underline{26.34} \\
\bottomrule
\end{tabular*}
\end{table}

\begin{table*}[t]
\caption{\textbf{In-distribution results on MedSegFM.} Scores are percentages; Mean averages the displayed modalities. Bold and underline mark the best and second-best among models using public medical data. The gray BiomedParse-V row is a closed-data baseline, excluded from this ranking. $\dagger$ denotes upstream medical training; Figure~\ref{fig:cost} compares fine-tuning cost.}
\label{tab:main}
\centering
{\fontsize{8.1}{9.6}\selectfont
\setlength{\tabcolsep}{0pt}
\renewcommand{\arraystretch}{1.26}
\begin{tabular}{@{}>{\raggedright\arraybackslash}m{63.5pt}@{\hspace{3pt}}>{\raggedright\arraybackslash}m{45.5pt}*{16}{>{\centering\arraybackslash}m{\dimexpr(\linewidth-112pt)/16\relax}}@{}}
\toprule
& & \multicolumn{4}{c}{CT} & \multicolumn{4}{c}{MR} & \multicolumn{2}{c}{US} & \multicolumn{2}{c}{PET} & \multicolumn{2}{c}{Micro} & \multicolumn{2}{c}{Mean} \\
\cmidrule(lr){3-6}\cmidrule(lr){7-10}\cmidrule(lr){11-12}\cmidrule(lr){13-14}\cmidrule(lr){15-16}\cmidrule(l){17-18}
Model & Training data & F1 & \makecell{DSC-\\TP} & DSC & NSD & F1 & \makecell{DSC-\\TP} & DSC & NSD & DSC & NSD & F1 & \makecell{DSC-\\TP} & F1 & \makecell{DSC-\\TP} & DSC & F1 \\
\midrule
SAM3 & -- & 2.81 & 2.94 & 22.62 & 21.26 & 0.00 & 0.00 & 10.76 & 11.69 & 0.00 & 0.00 & 0.00 & 0.00 & 0.00 & 0.00 & 11.13 & 0.70 \\
MedSAM3 & 4 datasets & 22.10 & 45.08 & 17.87 & 18.48 & 13.06 & 37.78 & 18.24 & 25.00 & 20.57 & 25.26 & 9.39 & 48.13 & 14.76 & 29.07 & 18.89 & 14.83 \\
Medical SAM3-2D & 33 datasets & 4.10 & 7.98 & 7.39 & 8.63 & 0.70 & 2.47 & 15.77 & 16.91 & 5.95 & 14.72 & 0.00 & 0.00 & 5.11 & 14.59 & 9.70 & 2.48 \\
Medical SAM3-3D & 33 datasets & 31.57 & 49.77 & 9.93 & 11.98 & 25.26 & 54.41 & 23.08 & 32.37 & 31.94 & 33.08 & 9.94 & 57.03 & 6.26 & 18.69 & 21.65 & 18.26 \\
VoxTell & 158 datasets & 3.24 & 11.94 & 46.55 & 46.70 & 3.80 & 9.89 & 38.62 & 45.20 & 0.23 & 1.22 & 16.93 & 52.31 & 0.00 & 0.00 & 28.47 & 5.99 \\
\midrule
Text3DSAM & MedSegFM & 11.46 & 19.95 & 67.07 & 60.95 & 11.63 & 33.29 & 52.26 & 59.35 & 83.37 & 81.17 & 8.98 & 49.95 & 13.44 & 55.05 & 67.57 & 11.38 \\
CAT & MedSegFM & 30.03 & 37.00 & 72.11 & 72.27 & 13.75 & 28.13 & 54.15 & 61.93 & 85.94 & 83.60 & 10.98 & 27.79 & 3.13 & 36.28 & 70.73 & 14.47 \\
ESICA & MedSegFM & 22.56 & 41.79 & 67.96 & 66.09 & 24.44 & 50.47 & 60.82 & 69.21 & 87.20 & 86.72 & 15.93 & \underline{75.78} & 14.52 & 65.54 & 71.99 & 19.36 \\
SAT & \makecell[l]{SAT-DS$^{\dagger}$\\+ MedSegFM} & 25.25 & 39.40 & 67.80 & 67.26 & 12.28 & 27.28 & 56.10 & 66.69 & 85.58 & 79.24 & \textbf{42.00} & \textbf{78.63} & 21.62 & 45.74 & 69.83 & 25.29 \\
Medal-S & \makecell[l]{SAT-DS$^{\dagger}$\\+ MedSegFM} & 40.36 & 51.32 & \textbf{81.87} & \textbf{81.58} & 48.43 & 66.66 & \underline{61.91} & \underline{70.85} & 82.46 & 79.53 & \underline{33.68} & 71.02 & \textbf{33.54} & \underline{72.26} & \underline{75.41} & 39.00 \\
\refcell{BiomedParse-V} & \refcell{\shortstack[l]{Closed med.$^{\dagger}$\\[-0.45ex]+ MedSegFM}} & \refcell{51.19} & \refcell{67.49} & \refcell{85.12} & \refcell{89.65} & \refcell{53.17} & \refcell{70.53} & \refcell{73.96} & \refcell{86.64} & \refcell{90.50} & \refcell{91.35} & \refcell{31.32} & \refcell{71.85} & \refcell{20.84} & \refcell{66.96} & \refcell{83.19} & \refcell{39.13} \\
\specialrule{\lightrulewidth}{0.10em}{0.22em}
\oursD{} & MedSegFM & \underline{45.48} & \underline{54.27} & \underline{77.69} & \underline{74.71} & \underline{56.62} & \textbf{76.03} & \textbf{65.46} & \textbf{74.69} & \textbf{90.12} & \textbf{91.21} & 30.99 & 74.26 & \underline{28.84} & \textbf{75.53} & \textbf{77.76} & \textbf{40.48} \\
\oursT{} & MedSegFM & \textbf{51.59} & \textbf{55.03} & 70.02 & 70.51 & \textbf{57.38} & \underline{71.77} & 60.88 & 69.16 & \underline{89.23} & \underline{89.84} & 25.26 & 63.32 & 26.07 & 70.02 & 73.38 & \underline{40.08} \\
\bottomrule
\end{tabular}}

\end{table*}

\paragraph{External dataset results.}
\ours{} transfers best to external CT, is on par with the strongest baseline on MR, and segments PET organs far more accurately than every baseline. On RAOS-Real, both variants exceed every baseline in Dice and NSD; \oursD{} reaches 78.9 Dice, 4.4 above BiomedParse-V, which leads semantic Dice on MedSegFM (Table~\ref{tab:main}). On LiQA, \oursD{} and BiomedParse-V are close (93.1 vs.\ 92.2 Dice). On QUADRA-HC, prompted with the organ name alone (MedSegFM pairs PET only with lesions), \oursD{} reaches 45.3 Dice and \oursT{} 45.0, whereas every baseline stays below 10 and the three adapted on the same pool below 5. Figure~\ref{fig:qualitative-external} shows one case per dataset: \ours{} stays close to the ground truth on CT (row 1), MR (row 4), and PET (row 5), whereas the baselines miss or fragment most PET organs.

\paragraph{Organ features across modalities.}
The image features of \oursD{} suggest why the transfer to PET occurs: PET organs lie near the same organs in CT and MR. We average image-encoder features, taken before text conditioning, over each organ instance's ground-truth mask and compare instances by cosine similarity in this feature space (protocol in Appendix~\ref{app:pet-perorgan}); Figure~\ref{fig:modality-tsne} visualizes them with t-SNE~\citep{vandermaaten2008tsne}. For each of 260 QUADRA-HC PET organ instances, we check whether its nearest CT or MR instance is the same organ. With MedSegFM CT and MR as the reference, this holds for 94.6\% of PET instances with \oursD{} and 78.8\% with SAM3 (chance: 23.1\%); with external RAOS-Real CT as the reference, it holds for 86.5\% and 48.5\% (chance: 22.3\%). In \oursD{}, instances of the same organ mostly group together across modalities. SAM3 already groups organs to some extent, but it splits organs such as the liver and spleen into distant clusters and segments almost no PET organs (0.4 Dice).
\begin{figure}[!t]
\centering
\includegraphics[width=\linewidth]{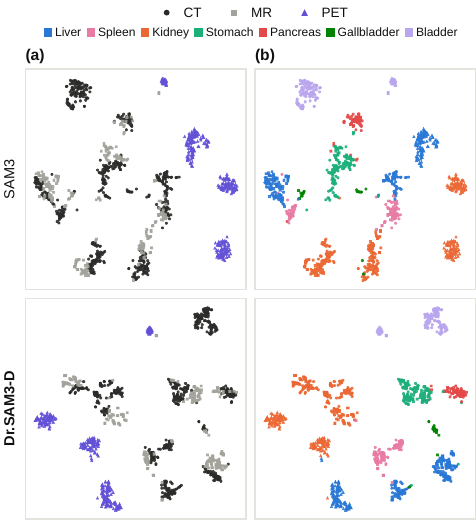}
\caption{\textbf{Organ features across modalities.} t-SNE of image-encoder features of organ instances, averaged within ground-truth masks, from MedSegFM validation CT and MR and from QUADRA-HC PET, whose organs are not labeled in training; one joint embedding per model (rows). (a) Colored by modality; (b) colored by organ. Marker shape denotes modality.}
\label{fig:modality-tsne}
\end{figure}

\paragraph{SAM3-based models.}
Medical fine-tuning of SAM3 does not by itself ensure transfer. MedSAM3 (4 medical datasets) and the two Medical SAM3 variants (33 medical datasets) fall below SAM3 without medical training on RAOS-Real, whereas \oursD{} gains 49.4 Dice over SAM3 and leads every SAM3-based model on all three external datasets (Table~\ref{tab:external}).

\subsection{Robustness to CT Intensity Conversion}
\label{sec:analysis}
The evaluated models take 8-bit inputs, so CT volumes are converted from Hounsfield units; the chosen window affects the accuracy of deep networks~\citep{lee2018window}, and public datasets do not share one convention. We evaluate the 93 RAOS-Real cases under three conversions in current use (defined in Appendix~\ref{app:external-protocol}): the W400/L40 window of MedSegFM and MedSAM~\citep{ma2024medsam}, the clipping range of the RAOS authors' nnU-Net~\citep{isensee2021nnunet}, and the per-volume 0.5--99.5 percentile stretch that MedSAM applies to non-CT modalities. \oursD{} and \oursT{} change by at most 2.1 and 4.7 Dice, whereas BiomedParse-V, Medal-S, and Text3DSAM lose 17.9, 31.6, and 37.0 (Table~\ref{tab:raos-conversions}). The gap to BiomedParse-V thus grows from 4.4 Dice under W400/L40 to 20.2 under the percentile stretch. In Figure~\ref{fig:qualitative-external} (rows 1--3), these baselines lose more organs as the conversion departs from W400/L40, whereas \ours{} keeps nearly the same masks. Widening the window on 36 MedSegFM validation CT volumes shows the same pattern (Table~\ref{tab:window-sweep} in Appendix~\ref{app:feature-analysis}).
\begin{table}[!t]
\caption{\textbf{RAOS-Real under three conversions of the raw HU values.} The same 93 cases and 12 organs; only the conversion to 8-bit input changes. $\Delta$ is the gap between the highest and lowest DSC across the three conversions. Bold and underline mark the best and second-best values per DSC and NSD column.}
\label{tab:raos-conversions}
\centering
\fontsize{8.0}{9.5}\selectfont
\setlength{\tabcolsep}{1.5pt}
\renewcommand{\arraystretch}{1.12}
\begin{tabular*}{\linewidth}{@{\extracolsep{\fill}}l*{6}{>{\centering\arraybackslash}p{19pt}}c@{}}
\toprule
 & \multicolumn{2}{c}{W400/L40} & \multicolumn{2}{c}{nnU-Net} & \multicolumn{2}{c}{Percentile} & \\
\cmidrule(lr){2-3}\cmidrule(lr){4-5}\cmidrule(lr){6-7}
Model & DSC & NSD & DSC & NSD & DSC & NSD & $\Delta\!\downarrow$ \\
\midrule
SAM3 & 29.54 & 26.38 & 36.52 & 33.10 & 37.67 & 33.73 & 8.13 \\
Medical SAM3-2D & 3.65 & 3.92 & 4.19 & 3.32 & 4.62 & 3.47 & 0.97 \\
MedSAM3 & 23.81 & 18.30 & 14.15 & 10.23 & 13.61 & 9.81 & 10.20 \\
Medical SAM3-3D & 16.64 & 14.03 & 15.44 & 12.92 & 15.33 & 12.43 & 1.31 \\
Text3DSAM & 54.24 & 39.09 & 26.88 & 15.02 & 17.28 & 9.48 & 36.96 \\
Medal-S & 70.57 & 62.36 & 39.69 & 26.28 & 38.96 & 25.69 & 31.61 \\
BiomedParse-V & 74.52 & 69.47 & 66.21 & 58.72 & 56.61 & 48.36 & 17.91 \\
\midrule
\oursD{} & \textbf{78.92} & \textbf{72.12} & \textbf{78.07} & \textbf{70.34} & \textbf{76.82} & \textbf{68.22} & 2.10 \\
\oursT{} & \underline{77.01} & \underline{71.50} & \underline{74.18} & \underline{67.24} & \underline{72.27} & \underline{63.93} & 4.74 \\
\bottomrule
\end{tabular*}
\end{table}

\paragraph{SAM3-based models across conversions.}
All SAM3-initialized models vary by at most 10.2 Dice across the three conversions, whereas the three models with other initializations lose 17.9 to 37.0 (Table~\ref{tab:raos-conversions}). Among SAM3-initialized models, only \ours{} is also accurate: SAM3 without medical training stays far below it (29.5--37.7 Dice), and the medically fine-tuned SAM3 models fall below SAM3 under every conversion. In Figure~\ref{fig:qualitative-external}, SAM3 misses the intestine and colon, and Medical SAM3-3D mislabels large regions.

\subsection{In-Distribution Benchmark and Efficiency}
\label{sec:main-results}
\paragraph{Quantitative comparisons.}
\ours{} leads instance segmentation on MedSegFM (Table~\ref{tab:main}): \oursD{} has the highest mean instance F1 (40.5, vs.\ 39.1 for BiomedParse-V), and \oursT{} is close (40.1). For semantic segmentation, \oursD{} has the highest mean Dice among models trained on public medical data (77.8, vs.\ 75.4 for Medal-S) and leads on MR and US, while Medal-S leads on CT; the closed-data BiomedParse-V reaches 83.2. Against the baselines without upstream medical training (Text3DSAM, CAT, and ESICA), the margin is larger: they reach at most 19.4 mean F1 and 72.0 mean Dice.
\begin{figure}[!t]
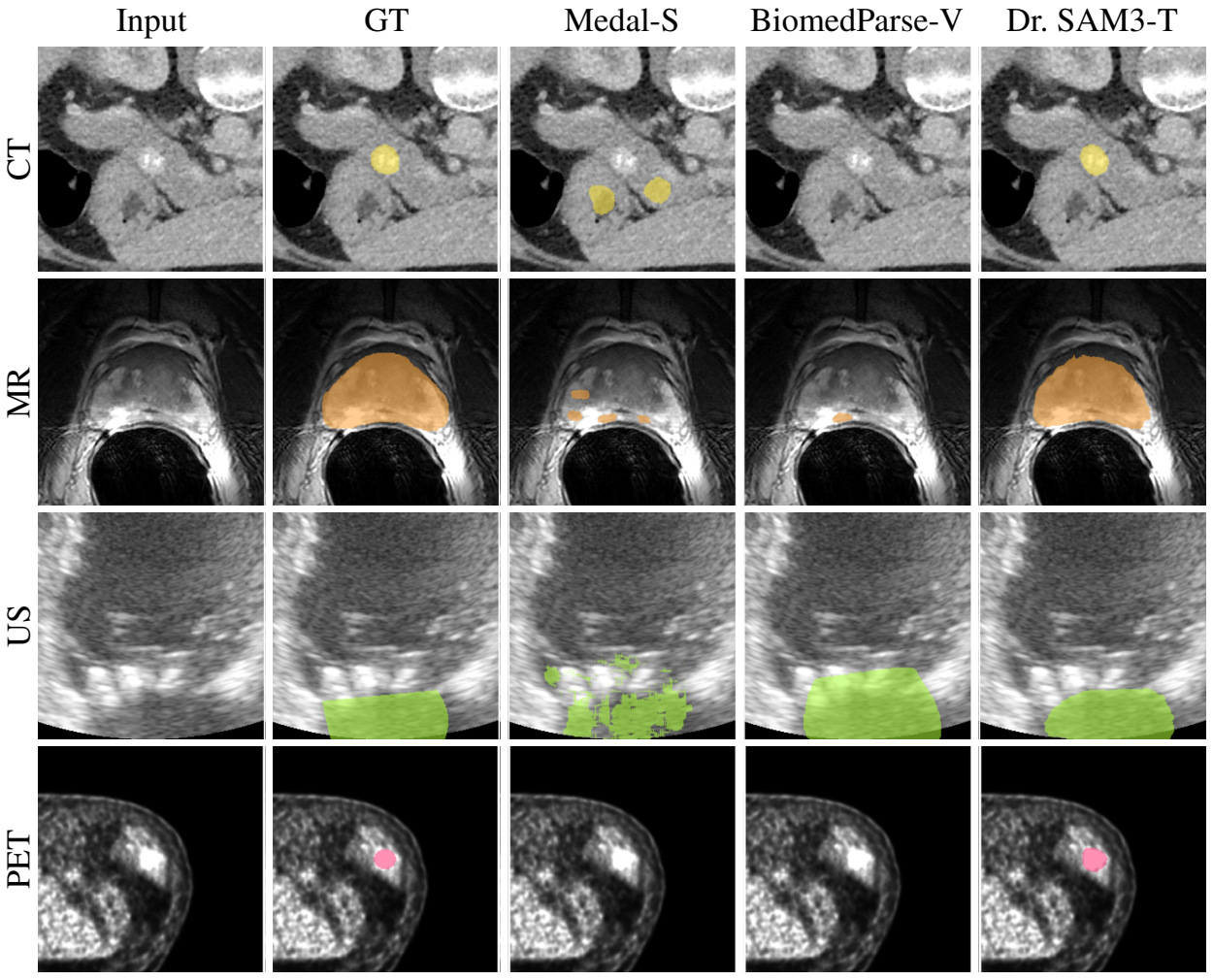

\centering
{\fontsize{6.5}{7.5}\selectfont
\setlength{\tabcolsep}{0.75pt}
\renewcommand{\arraystretch}{0.9}
\newcommand{\qdir}{figures/pdfs_medicalsam3_medsam3_oursfinal_gtbbox_crop_zoom_classcolor}
\newcommand{\qpanel}[3]{\raisebox{-0.5\height}{\includegraphics[width=0.186\linewidth,trim=#1 0 #2 0,clip]{\qdir/#3}}}
\newcommand{\qrow}[2]{\raisebox{-0.5\height}{\rotatebox{90}{#1}} & \qpanel{0}{1296}{#2} & \qpanel{144}{1152}{#2} & \qpanel{1008}{288}{#2} & \qpanel{1152}{144}{#2} & \qpanel{1296}{0}{#2}}
\begin{tabular}{@{}c*{5}{c}@{}}
 & Input & GT & Medal-S & BiomedParse-V & Dr.~SAM3-T \\[1pt]
\qrow{CT}{CT_instance/med_CT_instance_r01_CT_Pancreas_tumors.pdf} \\ \noalign{\vskip 1.5pt}
\qrow{MR}{MR_instance/med_MR_instance_r01_MR_Prostate.pdf} \\ \noalign{\vskip 1.5pt}
\qrow{US}{Ultrasound_semantic/med_Ultrasound_semantic_r01_ultrasound_Left_Atrium.pdf} \\ \noalign{\vskip 1.5pt}
\qrow{PET}{PET_instance/med_PET_instance_r01_PET_Lesion.pdf} \\
\end{tabular}}
\caption{\textbf{Qualitative comparisons on MedSegFM validation.} Prompts: CT Pancreas tumors, MR Prostate, Ultrasound Left atrium, and PET Lesion. Appendix~\ref{app:additional-qualitative} shows more models and examples.}
\label{fig:qual-indist-main}
\end{figure}

\paragraph{Qualitative comparisons.}
In Figure~\ref{fig:qual-indist-main}, Medal-S and BiomedParse-V miss the CT tumor and the PET lesion and recover little of the MR prostate, whereas \oursT{} stays close to the ground truth in all four cases.

\paragraph{Detection versus propagation.}
Propagation suits small CT and MR targets: \oursT{} has the highest CT and MR instance F1 (Table~\ref{tab:main}) and reaches 52.8 class-macro F1 on the 11 CT and MR tumor and lesion classes, versus 42.1 for \oursD{} and 49.9 for BiomedParse-V (Table~\ref{tab:tumor-main}). Slice-wise detection is stronger on PET and microscopy instances and on semantic classes. \oursT{} is thus the better choice for CT and MR tumors and lesions, and \oursD{} for other targets.
\begin{table}[t]
\caption{\textbf{CT and MR tumor and lesion classes on MedSegFM.} Instance F1 (\%) for all 11 classes; the last row is the unweighted class average. Bold marks the best value in each row. Table~\ref{tab:tumor-perclass} in Appendix~\ref{app:tumor-lesion} adds SAT, CAT, and the number of volumes per class.}
\label{tab:tumor-main}
\centering
\fontsize{7.5}{9}\selectfont
\setlength{\tabcolsep}{1pt}
\renewcommand{\arraystretch}{1.05}
\begin{tabular*}{\linewidth}{@{\extracolsep{\fill}}l*{5}{>{\centering\arraybackslash}p{26pt}}@{}}
\toprule
 & Text3D & & Biomed & \multicolumn{2}{c}{\ours{}} \\[-2.5pt]
\cmidrule(l){5-6}
Class & SAM & Medal-S & Parse-V & D & T \\
\midrule
\multicolumn{6}{@{}l}{\textit{CT}} \\
Adrenocortical carcinoma & 25.0 & 58.3 & 58.3 & 62.5 & \textbf{100.0} \\
Colon cancer primaries & 12.5 & 32.1 & 58.3 & 57.5 & \textbf{65.3} \\
Lung lesions & 0.0 & 24.0 & 44.8 & 36.5 & \textbf{45.7} \\
Head-neck cancer & 62.5 & 86.1 & \textbf{100.0} & 87.8 & 80.6 \\
Lymph node & 6.8 & \textbf{38.0} & 26.0 & 12.2 & 22.4 \\
Pancreas tumors & 6.9 & 39.9 & \textbf{58.3} & 37.3 & 54.9 \\
Lesion & 0.5 & \textbf{9.4} & 7.8 & 6.7 & 6.9 \\
Liver tumors & 12.5 & 44.6 & 59.4 & 63.7 & \textbf{70.8} \\
Kidney lesions & 7.3 & 56.5 & \textbf{76.7} & 63.2 & 72.3 \\
\midrule
\multicolumn{6}{@{}l}{\textit{MR}} \\
Prostate lesion & 0.0 & 0.0 & \textbf{11.1} & 0.0 & 0.0 \\
GTVp and GTVn tumor & 7.1 & 44.8 & 47.8 & 35.7 & \textbf{61.9} \\
\midrule
Class average & 12.8 & 39.4 & 49.9 & 42.1 & \textbf{52.8} \\
\bottomrule
\end{tabular*}
\end{table}

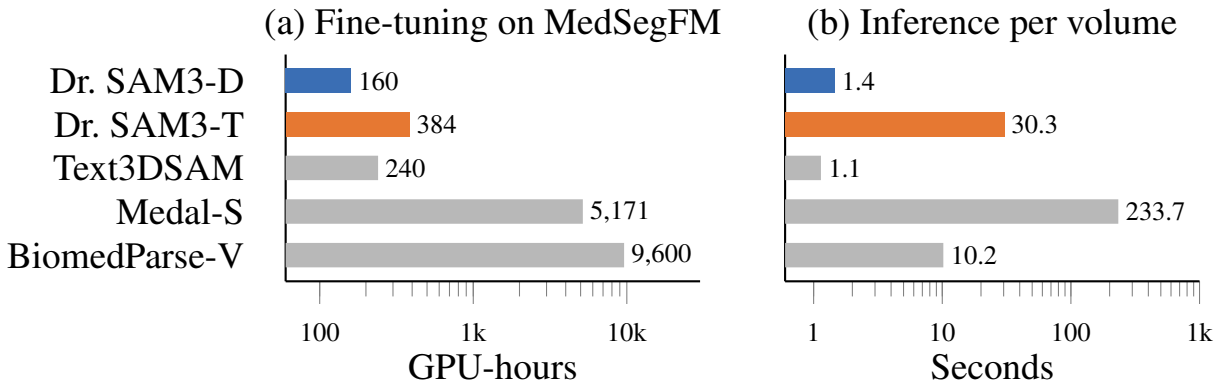
\begin{figure}[t]
\centering
\begin{tikzpicture}[font=\scriptsize]
\begin{axis}[name=ft, scale only axis,
  width=78pt, height=1.5cm,
  xbar, bar width=4.6pt, bar shift=0pt,
  xmode=log, log origin=infty, xmin=60, xmax=30000,
  xtick={100,1000,10000}, xticklabels={100,1k,10k},
  symbolic y coords={D,T,TX,MS,BP}, ytick={D,T,TX,MS,BP}, y dir=reverse, enlarge y limits=0.15,
  yticklabels={Dr.~SAM3-D, Dr.~SAM3-T, Text3DSAM, Medal-S, BiomedParse-V},
  axis x line*=bottom, axis y line*=left, ytick style={draw=none}, xtick align=outside,
  yticklabel style={font=\scriptsize}, xticklabel style={font=\tiny},
  xlabel style={font=\scriptsize, yshift=1.0ex}, title style={font=\scriptsize, yshift=-1.6ex},
  title={(a) Fine-tuning on MedSegFM}, xlabel={GPU-hours},
  point meta=explicit symbolic, nodes near coords,
  every node near coord/.style={font=\tiny, anchor=west, inner sep=1.2pt},
  clip=false]
\addplot[fill=black!28, draw=none] coordinates {(240,TX) [240] (5171,MS) [5{,}171] (9600,BP) [9{,}600]};
\addplot[fill=drsamT, draw=none] coordinates {(384,T) [384]};
\addplot[fill=drsamD, draw=none] coordinates {(160,D) [160]};
\end{axis}
\begin{axis}[at={(ft.south east)}, anchor=south west, xshift=1.6em, scale only axis,
  width=78pt, height=1.5cm,
  xbar, bar width=4.6pt, bar shift=0pt,
  xmode=log, log origin=infty, xmin=0.6, xmax=1000,
  xtick={1,10,100,1000}, xticklabels={1,10,100,1k},
  symbolic y coords={D,T,TX,MS,BP}, ytick={D,T,TX,MS,BP}, y dir=reverse, enlarge y limits=0.15,
  yticklabels={},
  axis x line*=bottom, axis y line*=left, ytick style={draw=none}, xtick align=outside,
  xticklabel style={font=\tiny},
  xlabel style={font=\scriptsize, yshift=1.0ex}, title style={font=\scriptsize, yshift=-1.6ex},
  title={(b) Inference per volume}, xlabel={Seconds},
  point meta=explicit symbolic, nodes near coords,
  every node near coord/.style={font=\tiny, anchor=west, inner sep=1.2pt},
  clip=false]
\addplot[fill=black!28, draw=none] coordinates {(1.140,TX) [1.1] (233.651,MS) [233.7] (10.191,BP) [10.2]};
\addplot[fill=drsamT, draw=none] coordinates {(30.267,T) [30.3]};
\addplot[fill=drsamD, draw=none] coordinates {(1.449,D) [1.4]};
\end{axis}
\end{tikzpicture}
\caption{\textbf{Adaptation and inference cost.} (a) Fine-tuning GPU-hours on MedSegFM, excluding upstream pretraining. (b) Median seconds per semantic volume, listed in Table~\ref{tab:latency} of Appendix~\ref{app:efficiency}.}
\label{fig:cost}
\end{figure}

\paragraph{Efficiency.}
Adapting SAM3 takes 160 GPU-hours for \oursD{} and 384 for \oursT{}, whose propagation also slows inference (Figure~\ref{fig:cost}). Compared with Medal-S and BiomedParse-V, the baselines closest in accuracy, \oursD{} needs 32 and 60 times fewer fine-tuning GPU-hours and runs about 160 and 7 times faster per semantic volume.

\begin{table}[t]
\caption{\textbf{Detector training ablation.} DSC (\%) on the held-out 2D diagnostic split after four epochs from SAM3. The first four rows are cumulative; the two RFS rows are alternatives, and the full recipe adds the negative-slice cap to oversampled RFS. $\Delta_{\rm rare}$: gain on 31 rare classes over the modality-prefix row.}
\label{tab:detector-ablation}
\centering
\fontsize{7.5}{9.0}\selectfont
\setlength{\tabcolsep}{1.5pt}
\renewcommand{\arraystretch}{1.12}
\begin{tabular*}{\linewidth}{@{\extracolsep{\fill}}l*{7}{c}@{}}
\toprule
Variant & CT & MR & PET & US & Micro & Mean & $\Delta_{\rm rare}$ \\
\midrule
Plain detector fine-tuning & 83.65 & 47.69 & 5.36 & 29.16 & 26.26 & 38.42 & -- \\
+ Modality-balanced caps & 82.02 & 46.91 & 38.43 & 77.31 & 28.38 & 54.61 & -- \\
+ Patch split & 81.88 & 48.29 & 41.64 & 76.03 & 38.01 & 57.17 & -- \\
+ Modality-prefixed prompts & 82.05 & 49.79 & 42.97 & 75.31 & 39.23 & 57.87 & -- \\
\midrule
+ Capped volume RFS & 82.74 & 53.51 & 36.77 & 76.55 & 40.64 & 58.04 & +11.51 \\
+ Oversampled volume RFS & 82.60 & 52.61 & 35.18 & 74.76 & 39.97 & 57.02 & +12.40 \\
+ Negative-slice cap (full) & 82.66 & 52.53 & 45.79 & 72.66 & 40.44 & 58.82 & +12.67 \\
\bottomrule
\end{tabular*}
\end{table}

\begin{table}[!t]
\caption{\textbf{Tracker and voting ablations.} (a) Instance F1 (\%) for eight-slice clips with a fixed detector. Default: SAM3's random-stride clips; Ours: volume-to-video adaptation (Section~\ref{sec:method-volume-video}). (b) DSC (\%) of \oursT{} before (Axial) and after (Voted) cross-view label voting (Section~\ref{sec:method-voting}). CT and MR: MedSegFM validation; RAOS: RAOS-Real.}
\label{tab:tracker-ablation}
\centering
\fontsize{7.5}{9}\selectfont
\setlength{\tabcolsep}{1pt}
\renewcommand{\arraystretch}{1.12}
\begin{minipage}[t]{0.565\linewidth}
\begin{tabular*}{\linewidth}{@{\extracolsep{\fill}}lrrrrr@{}}
\toprule
(a) & CT & MR & PET & Micro & Mean \\
\midrule
Default & 48.45 & 32.97 & 18.72 & 16.99 & 29.28 \\
Ours & 51.59 & 57.38 & 25.26 & 26.07 & 40.08 \\
\midrule
$\Delta$ & +3.14 & +24.41 & +6.54 & +9.08 & \textbf{+10.80} \\
\bottomrule
\end{tabular*}
\end{minipage}\hfill
\begin{minipage}[t]{0.405\linewidth}
\begin{tabular*}{\linewidth}{@{\extracolsep{\fill}}lrrr@{}}
\toprule
(b) & CT & MR & RAOS \\
\midrule
Axial & 63.93 & 60.36 & 74.36 \\
Voted & 70.02 & 60.88 & 77.01 \\
\midrule
$\Delta$ & +6.09 & +0.52 & +2.65 \\
\bottomrule
\end{tabular*}
\end{minipage}
\end{table}

\subsection{Ablations}
\label{sec:detablation}

\paragraph{Detector adaptation.}
Our training choices raise mean Dice by 20.4 points over plain fine-tuning, which caps each volume at ten slices (Table~\ref{tab:detector-ablation}). Modality-balanced caps give the largest gain (+16.2) through PET and US exposure; patch splitting helps dense microscopy vessels; modality-prefixed prompts add 0.7; oversampled volume RFS adds 12.4 on 31 rare classes; and negative-slice capping recovers PET.

\paragraph{Tracker adaptation and voting.}
With the detector fixed, volume-to-video adaptation raises mean instance F1 by 10.8 points over eight-slice random-stride clips, in all four instance modalities and most on MR, by 24.4 points (Table~\ref{tab:tracker-ablation}a). Cross-view label voting mainly helps CT, raising the Dice of \oursT{} from 63.9 to 70.0 on MedSegFM and from 74.4 to 77.0 on RAOS-Real, but barely changes MR (Table~\ref{tab:tracker-ablation}b).

\section{Conclusion}
\label{sec:discussion}
A text-prompted model is useful on new medical data only if it transfers to new collections and tolerates routine preprocessing choices. \ours{} meets both requirements while keeping SAM3's architecture; its training recipe addresses the modality and rare-target imbalance of the medical training pool and learns mask propagation from adjacent slices. It leads the evaluated text-prompted medical models in Dice on external CT, MR, and PET data and stays stable under CT intensity conversions that degrade several of them. It also needs over 30 times fewer fine-tuning GPU-hours than the baselines closest in accuracy. This generalization, robustness, and low adaptation cost make \ours{} practical for segmenting new medical volumes from class names alone.

\FloatBarrier
\par\label{sec:end-main}
{\small
\bibliographystyle{ieeenat_fullname}
\bibliography{references}
}
\clearpage
\setcounter{topnumber}{3}
\setcounter{totalnumber}{3}
\renewcommand{\topfraction}{0.9}
\setcounter{dbltopnumber}{3}
\renewcommand{\dbltopfraction}{0.9}
\renewcommand{\dblfloatpagefraction}{0.8}
\renewcommand{\floatpagefraction}{0.8}
\appendix
\section*{Appendix}
\makeatletter
\setlength{\@fptop}{0pt}
\setlength{\@fpsep}{12pt}
\setlength{\@fpbot}{0pt plus 1fil}
\makeatother
\section{Method Details}
\label{app:method-details}
\subsection{Sampling Rules}
\label{app:sampling-algorithms}

\begin{figure*}[tp]
\centering
\includegraphics[height=0.246\linewidth,trim=5 262 44 6,clip]{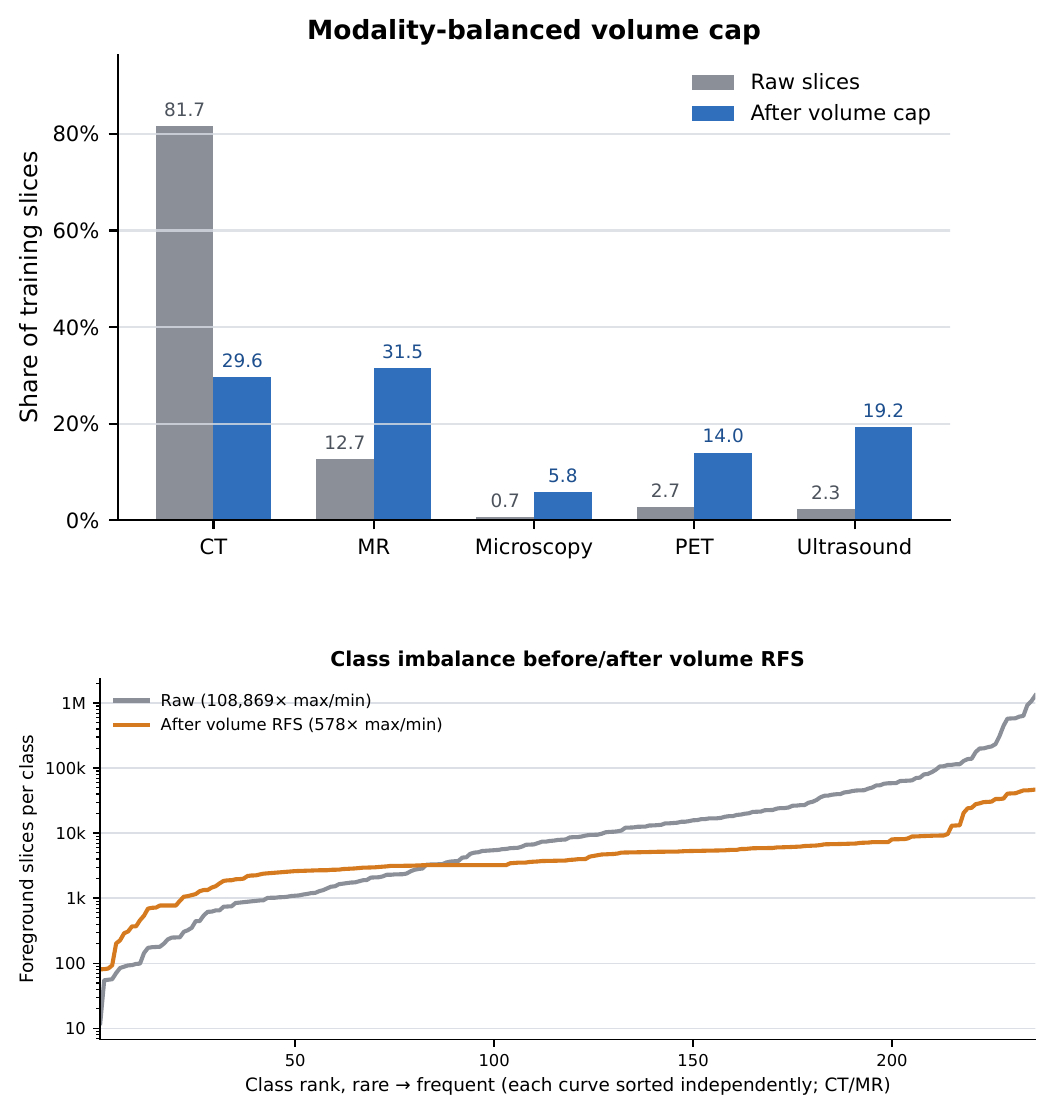}\hfill
\includegraphics[height=0.246\linewidth,trim=6 5 5 309,clip]{figures/sampling_balance_stacked.pdf}
\caption{\textbf{Effect of modality caps and volume RFS on detector sampling.} Left: share of training slices by modality. Right: foreground slices per CT and MR class before and after volume RFS. The sampler compresses the raw CT-dominated slice distribution while increasing effective exposure for smaller modalities and rare-class volumes.}
\label{fig:modality-rfs-balance}
\end{figure*}

\paragraph{Modality-cap details.}
The modality caps are computed from training-set volume counts only. In the final detector sampler, $K_\mathrm{CT}=4$ and $K_\mathrm{MR}=7$, while PET, US, and microscopy are uncapped. This reduces CT from 81.7\% of the raw slices to about 30\% of a sampled epoch (Figure~\ref{fig:modality-rfs-balance}, left), and Table~\ref{tab:training-details} lists the resulting epoch mix.

\paragraph{Trigger rules.}
The patch-split and negative-slice rules of Section~\ref{sec:method-prompt} are fixed from training annotations. Let $\mathcal{S}_{m,c}^{+}$ denote the positive training slices for a modality--class pair, and $I(s,c)$ the number of class-$c$ instances on slice $s$. The quadrant-split path is used when
\begin{equation}
\max_{s\in\mathcal{S}_{m,c}^{+}} I(s,c)>Q,
\end{equation}
where $Q=200$ is the detector's query capacity. Splitting distributes the instance field across four detector inputs while preserving a larger effective canvas for fine structures; other prompts use global resizing. For the negative-slice cap, let $N_m^{-}$ and $N_m^{+}$ be the raw zero-annotation and positive slice counts in modality $m$. The cap applies when
\begin{equation}
\rho_m=\frac{N_m^{-}}{N_m^{+}+N_m^{-}}>0.2,
\end{equation}
and limits the sampled negative-slice fraction to 20\% while retaining negatives for no-object calibration.

\subsection{Volume RFS Algorithm and Threshold Choice}
\label{app:rfs-algorithm}

\begin{algorithm*}[tp]
\caption{Per-epoch sampling with Capped or Oversampled volume RFS.}
\label{alg:rfs}
\begin{algorithmic}[1]
\Require Training set of volume groups; modality-wise non-empty-slice class frequencies $f_c$; threshold $t$; per-modality base $K_m$; RFS modalities $\mathcal{M}_{\mathrm{RFS}}$; oversampling $\in \{\mathrm{off}, \mathrm{on}\}$
\Ensure List of (volume, slice index) training samples for the epoch
\For{each volume group $g$ of modality $m$}
    \State $n_g \gets$ number of unique annotated slices in $g$
    \If{$m \notin \mathcal{M}_{\mathrm{RFS}}$}
        \State Sample $\min(n_g,K_m)$ slices from $g$ without replacement \Comment{base sampler}
    \Else
        \State $r_g \gets 1$
        \For{each class $c$ with at least one annotated slice in $g$}
            \State $r_c \gets \max(1, \sqrt{t / f_c})$ \Comment{slice-level per-class repeat factor}
            \State $r_g \gets \max(r_g,r_c)$
        \EndFor
        \State $K_\mathrm{eff} \gets \operatorname{round}_s(K_m \cdot r_g)$ \Comment{slices sampled from $g$ this epoch; $\operatorname{round}_s$ is stochastic rounding}
        \If{$K_\mathrm{eff} \le n_g$}
            \State Sample $K_\mathrm{eff}$ slices from $g$ without replacement
        \ElsIf{oversampling $= \mathrm{off}$}
            \State Take all $n_g$ slices once \Comment{Capped volume RFS}
        \Else
            \State Take all $n_g$ slices once, then sample $(K_\mathrm{eff} - n_g)$ additional slices from $g$ with replacement
        \EndIf
    \EndIf
\EndFor
\end{algorithmic}
\end{algorithm*}

\paragraph{Threshold choice.}
Algorithm~\ref{alg:rfs} exposes the threshold $t$, which controls how broadly volume RFS amplifies the long tail. In our training-set frequency analysis, the LVIS default $t = 0.001$ affects too few volume groups, so we use $t = 0.01$ to cover the rare-class tail more broadly. Table~\ref{tab:rfs-threshold} shows that Capped volume RFS on CT and MR groups with $t = 0.001$ gives only a $+2.61$ point gain on the rare-class subset, compared with $+11.51$ points for $t = 0.01$. Oversampled volume RFS at $t = 0.01$ raises the rare-class gain further to $+12.40$ points but lowers the mean by 1.0 point. Because volume RFS targets rare classes, we use Oversampled volume RFS with $t = 0.01$ on CT and MR groups in the final recipe.

\begin{table*}[tp]
\caption{\textbf{Volume RFS threshold ablation.} DSC (\%) on a held-out 2D diagnostic split from the 10\% training coreset after 4 epochs. $\Delta_\mathrm{rare}$ is the change in mean Dice on the $N=31$ rare-class subset relative to the modality-prefix row in Table~\ref{tab:detector-ablation}.}
\label{tab:rfs-threshold}
\centering
\footnotesize
\setlength{\tabcolsep}{2pt}
\begin{tabular*}{\linewidth}{@{\extracolsep{\fill}}lccccccc@{}}
\toprule
Variant & CT & MR & PET & US & Micro & Mean & $\Delta_\mathrm{rare}$ \\
\midrule
Capped volume RFS, $t=0.001$ & 81.92 & 49.76 & 35.20 & \textbf{79.09} & 31.71 & 55.54 & $+2.61$ \\
Capped volume RFS, $t=0.01$ & \textbf{82.74} & \textbf{53.51} & \textbf{36.77} & 76.55 & \textbf{40.64} & \textbf{58.04} & $+11.51$ \\
Oversampled volume RFS, $t=0.01$ & 82.60 & 52.61 & 35.18 & 74.76 & 39.97 & 57.02 & $+12.40$ \\
\bottomrule
\end{tabular*}
\end{table*}

\subsection{Negative-Slice Calibration Diagnostic}
\label{app:negfp}

Table~\ref{tab:negative-ratio} reports the training-set negative-slice ratio by modality. The ratio is computed as zero-annotation negative slices divided by raw slices within each modality. A modality triggers ratio-based negative-slice calibration when this ratio exceeds 20\%; PET is the only triggered modality, with a 48.8\% raw negative-slice ratio, and its final sampler caps negative slices at 20\%.

\begin{table*}[tp]
\caption{\textbf{Training-set negative-slice ratios by modality.} Values are computed from raw detector-training slices before PET negative-slice capping. Calibration is triggered when the raw negative-slice ratio exceeds 20\%.}
\label{tab:negative-ratio}
\centering
\small
\begin{tabular*}{\linewidth}{@{\extracolsep{\fill}}lrrr c@{}}
\toprule
Modality & Raw slices & Pos./neg. slices & Negative ratio & Triggered? \\
\midrule
CT & 3{,}516{,}524 & 3{,}164{,}003 / 352{,}521 & 10.0\% & No \\
MR & 546{,}053 & 504{,}882 / 41{,}171 & 7.5\% & No \\
Microscopy & 29{,}478 & 28{,}086 / 1{,}392 & 4.7\% & No \\
PET & 115{,}223 & 59{,}017 / 56{,}206 & \textbf{48.8\%} & \textbf{Yes} \\
Ultrasound & 98{,}080 & 98{,}001 / 79 & 0.08\% & No \\
\bottomrule
\end{tabular*}
\end{table*}

Table~\ref{tab:negfp} reports the Neg-FP rate, the fraction of held-out target-absent slices on which the detector alone predicts a non-empty mask. Without negative slices in training, the detector predicts a mask on 94.6\% of MR negative slices, so we keep negative slices at their natural ratio. Forcing a fixed 33\% positive ratio instead raises the aggregate rate from $0.019$ to $0.043$. Capping PET negative slices at 20\% keeps the PET rate at zero, so the cap adds PET positive exposure, which raises PET Dice in Table~\ref{tab:detector-ablation}, without adding PET false positives.

\begin{table*}[tp]
\caption{\textbf{Neg-FP rate by detector training regime (lower is better).} Per-modality sample sizes: CT $n=300$, MR $n=294$, PET $n=300$, microscopy $n=58$, aggregate $n=952$. US is excluded because its negative-slice ratio is below 0.1\% (no meaningful negative-slice subset exists).}
\label{tab:negfp}
\centering
\small
\begin{tabular*}{\linewidth}{@{\extracolsep{\fill}}lccccc@{}}
\toprule
Detector training regime & CT & MR & PET & Micro & Aggregate \\
\midrule
Positive-only sampling & 0.287 & 0.946 & 0.217 & 0.000 & 0.420 \\
33\% positive forcing & 0.010 & 0.109 & 0.000 & 0.000 & 0.043 \\
Baseline ($K$-cap, natural ratio) & 0.013 & 0.048 & 0.000 & 0.000 & 0.019 \\
\hspace{1em}+ Ratio-triggered negative-slice cap & 0.007 & 0.044 & 0.000 & 0.000 & 0.013 \\
\bottomrule
\end{tabular*}
\end{table*}

\subsection{Semantic Class-Mask Assembly}
\label{app:assembly}
\label{app:internal-results}
Our pipeline predicts class masks separately before assembling a multi-class semantic volume. We compare two assembly rules on the same frozen per-class predictions. Label-order assembly assigns an overlapping voxel to the last processed class, while confidence-based assembly assigns it to the highest-confidence class. Table~\ref{tab:assembly} compares their Dice with the detector and tracker held fixed. The effect of assembly is concentrated on CT.

Baselines use their own output pipelines, and instance metrics are unaffected by assembly. Tables~\ref{tab:main} and~\ref{tab:nnunet} use confidence-based assembly for both \ours{} models; the clip-length ablation in Table~\ref{tab:clip-length-ablation} uses label-order assembly for all tracker configurations. For \oursT{}, Table~\ref{tab:main} then applies cross-view label voting (Sec.~\ref{app:voting}).
\begin{table}[htbp]
\caption{\textbf{Semantic overlap resolution.} DSC (\%) for label-order and confidence-based class-mask assembly using the same frozen predictions. \oursT{} values precede the cross-view label voting used in Table~\ref{tab:main}.}
\label{tab:assembly}
\centering
\footnotesize
\setlength{\tabcolsep}{3pt}
\renewcommand{\arraystretch}{1.1}
\begin{tabular*}{\linewidth}{@{\extracolsep{\fill}}llrrr@{}}
\toprule
Model & Aggregation & Label-order & Confidence & Change \\
\midrule
\oursD{} & CT & 60.17 & 77.69 & +17.52 \\
& MR & 63.72 & 65.46 & +1.74 \\
& Ultrasound & 90.07 & 90.12 & +0.05 \\
& Modality mean & 71.32 & 77.76 & +6.44 \\
\midrule
\oursT{} & CT & 55.18 & 63.93 & +8.75 \\
& MR & 60.10 & 60.36 & +0.26 \\
& Ultrasound & 89.00 & 89.23 & +0.23 \\
& Modality mean & 68.09 & 71.17 & +3.08 \\
\bottomrule
\end{tabular*}
\end{table}

\subsection{Cross-View Label Voting}
\label{app:voting}
\begin{figure}[htbp]
\centering
\begin{tikzpicture}
\node[anchor=south west,inner sep=0] (img) at (0,0) {\includegraphics[width=\linewidth,trim=0 0 0 449,clip]{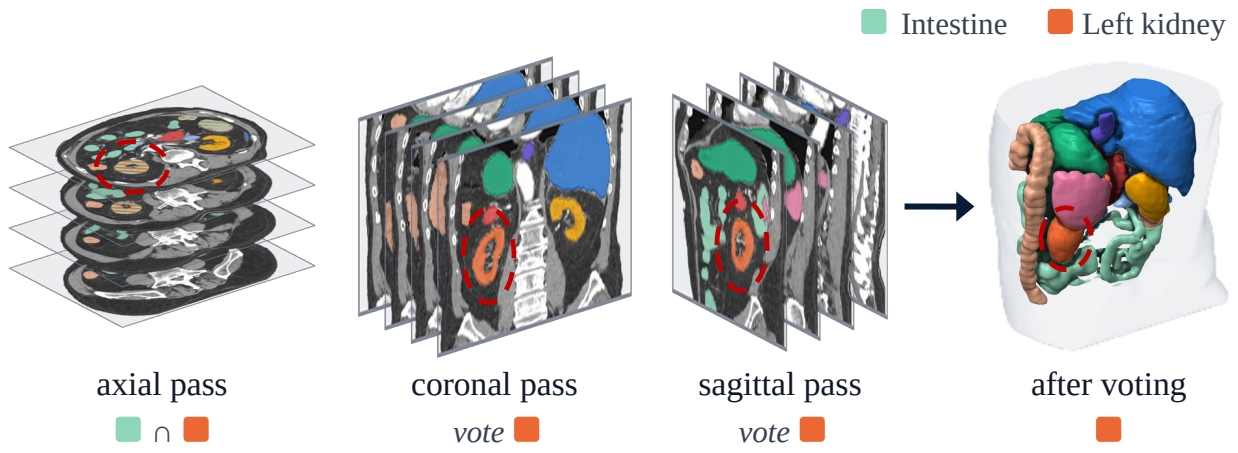}};
\begin{scope}[x={(img.south east)},y={(img.north west)}]
\fill[white] (0,0.879) rectangle (0.065,1);
\end{scope}
\end{tikzpicture}
\caption{\textbf{Cross-view label voting.} Coronal and sagittal passes relabel voxels claimed by more than one prompt in the axial pass, following multi-view majority voting~\citep{zhou2017fcnvoting}; elsewhere the axial prediction is kept.}
\label{fig:voting}
\end{figure}

Figure~\ref{fig:voting} illustrates cross-view label voting (Section~\ref{sec:method-voting}). For the coronal and sagittal passes, the volume is resampled to isotropic spacing (the smallest voxel spacing, coarsened if needed so that the longest side has at most 320 voxels), each slice is padded to a square, and the predicted masks are mapped back to the original grid by nearest-neighbor interpolation. With the axial pass, the three passes take about 2.8 times the axial compute; they are independent and can run in parallel, for example on separate GPUs, which keeps the wall-clock time close to that of the axial pass.

\section{Training Details and Data}
\label{app:training-details}

Training follows the detector-then-tracker schedule in Section~\ref{sec:implementation-details}. The detector phase updates the full SAM3 image detector from the public SAM3 checkpoint using the full MedSegFM detector pool and volume-level repeat factor sampling enabled for CT and MR groups. The tracker phase starts from the detector checkpoint, freezes the detector and prompt/image pathways, and updates only tracker propagation modules.

The benchmark provides class names as long descriptive sentences (e.g., ``Visualization of the pancreas in abdominal CT imaging''), but SAM3's prompt encoder is designed for short noun phrases. We therefore use the benchmark metadata to map each class description to a canonical anatomical noun phrase. The same mapping is applied consistently during both training and evaluation.

\begin{table*}[tp]
\caption{\textbf{Final training configuration.} Core hyperparameters for the detector and tracker phases.}
\label{tab:training-details}
\centering
\small
\setlength{\tabcolsep}{3.5pt}
\renewcommand{\arraystretch}{1.10}
\begin{tabular}{@{}p{0.14\linewidth}p{0.25\linewidth}p{0.54\linewidth}@{}}
\toprule
Phase & Parameter & Value \\
\midrule
\multirow{7}{*}{Both} & Hardware & $8\times$ A100~80G \\
& Global batch & 256 \\
& Epochs & 10 \\
& Optimizer & AdamW, bf16 \\
& Weight decay & 0.1 \\
& Gradient clip & 0.1 \\
& LR schedule & Inverse-square-root \\
\midrule
\multirow{11}{*}{Detector} & Trainable & Detector, image encoder, text encoder \\
& Frozen & Tracker \\
& Data & 4.3M slices, 17.4M annotations, 257 classes \\
& Prompt/canvas & Modality-prefixed names, $504\times504$ \\
& RFS threshold & $t=0.01$ for CT and MR volume groups \\
& Volume caps & $K_\mathrm{CT}=4$, $K_\mathrm{MR}=7$ \\
& Epoch mix & CT 151K, MR 161K, US 98K, PET 72K, Micro 29K \\
& Steps & 20.0K \\
& Training time & $\sim$20 h, 160 A100 GPU-hours \\
& LR & Main $2.24\times10^{-4}$, vision $7.0\times10^{-5}$, language $1.4\times10^{-5}$ \\
& Loss weights & Box/GIoU = 5/2, class/presence = 20/20, mask focal/Dice = 200/10, semantic/presence/Dice = 20/1/30 \\
\midrule
\multirow{10}{*}{Tracker} & Trainable & Tracker modules: memory attention, memory encoder, mask decoder \\
& Frozen & Detector, prompt/text pathway, image backbone \\
& Clip length & 8 slices \\
& Stride & 1 \\
& Temporal layout & Center-to-periphery sequencing; random time reversal off \\
& Padding/input & Short-clip padding, $504\times504$, RandomResize min 400 \\
& Steps & 15.8K \\
& Training time & $\sim$28 h, 224 A100 GPU-hours \\
& LR & Tracker $5\times10^{-5}$ \\
& Loss weights & Box/GIoU = 10/10, occlusion = 10, focal/Dice = 200/10 \\
\bottomrule
\end{tabular}
\end{table*}

\begin{figure*}[tp]
\centering
\includegraphics[width=\linewidth]{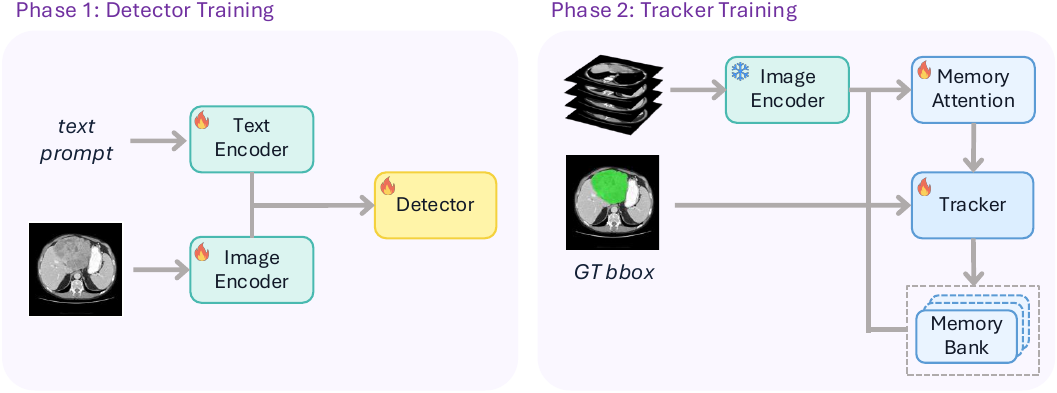}
\caption{\textbf{Detector--tracker training pipeline.} Phase~1 fine-tunes the SAM3 detector on 2D medical slices, and Phase~2 freezes the detector pathway while fine-tuning tracker propagation modules on volume-derived slice clips.}
\label{fig:training-pipeline}
\end{figure*}

\subsection{Training Data Composition}
\label{app:datasets}
The official MedSegFM training pool comprises 44.6K volume groups spanning 4.3M 2D slices/frames, with 17.4M annotations across 257 observed modality-prefixed classes. Per-class slice counts span four orders of magnitude. In our frequency analysis, 204 of the 257 classes (79\%) trigger volume RFS scaling ($r > 1$ at $t = 0.01$), and the rare tail extends to single-volume classes such as CT vasculature pelvis, which contains 12 source slices from one volume.

\subsection{Source Dataset Counts}
\label{app:dataset-counts}

Our recipe trains on the official MedSegFM training pool, organized into 75 source datasets across 5 modalities. Detector and tracker share the same source datasets but generate different training artifacts: the detector consumes 2D slices/frames, while the tracker consumes generated 3D videos. Table~\ref{tab:datasets-summary} reports per-modality totals, and Table~\ref{tab:datasets-perdataset} lists every source dataset with its detector image count and tracker video count.

\begin{table}[htbp]
\caption{\textbf{Training data summary by modality.} Detector training images are 2D slices or frames. Tracker counts are generated training videos, not raw subject counts.}
\label{tab:datasets-summary}
\centering
\small
\begin{tabular*}{\linewidth}{@{\extracolsep{\fill}}lrrr@{}}
\toprule
Modality & \#datasets & Detector imgs & Tracker vids \\
\midrule
CT & 29 & 3{,}516{,}524 & 59{,}227 \\
MR & 30 & 546{,}053 & 25{,}499 \\
PET & 1 & 115{,}223 & 1{,}246 \\
Ultrasound & 4 & 98{,}080 & 2{,}244 \\
Microscopy & 11 & 29{,}478 & 698 \\
\midrule
\textbf{Total} & \textbf{75} & \textbf{4{,}305{,}358} & \textbf{88{,}914} \\
\bottomrule
\end{tabular*}
\end{table}

\begin{table*}[tp]
\caption{\textbf{Per-dataset training counts across all 75 source datasets.} ``Det.'' is detector 2D image count; ``Trk.'' is tracker generated video/volume count.}
\label{tab:datasets-perdataset}
\centering
\scriptsize
\setlength{\tabcolsep}{3pt}
\begin{minipage}[t]{0.32\linewidth}
\centering
\textbf{CT (29 datasets)}\\[2pt]
\resizebox{\linewidth}{!}{%
\begin{tabular}{lrr}
\toprule
Dataset & Det. & Trk. \\
\midrule
AbdomenAtlas & 1{,}961{,}552 & 16{,}252 \\
TotalSeg-muscles & 281{,}051 & 2{,}194 \\
TotalSeg-cardiac & 237{,}349 & 2{,}114 \\
TotalSeg-organs & 232{,}894 & 2{,}118 \\
TotalSeg-vertebrae & 166{,}861 & 1{,}114 \\
AirwayTree & 114{,}966 & 560 \\
Abdomen1K & 110{,}739 & 2{,}000 \\
DeepLesion & 105{,}844 & 9{,}429 \\
LungLesion & 43{,}035 & 13{,}938 \\
Lungs & 42{,}460 & 838 \\
WholeBodyTumor & 39{,}986 & 816 \\
LymphNode & 29{,}968 & 1{,}962 \\
AMOS & 27{,}186 & 540 \\
LiverTumor & 20{,}912 & 1{,}312 \\
Aorta & 19{,}101 & 102 \\
PancreasTumor & 14{,}598 & 1{,}186 \\
KidneyTumor & 12{,}569 & 882 \\
Aeropath & 11{,}033 & 54 \\
Aortic-Dissection & 10{,}325 & 80 \\
TCIA-LCTSC & 7{,}137 & 108 \\
COVID19-Infection & 6{,}226 & 396 \\
TopCoW24 & 5{,}387 & 250 \\
SegRap-HNTumor & 4{,}820 & 432 \\
HaN-Seg & 4{,}199 & 76 \\
AdrenalTumor & 1{,}710 & 96 \\
MedSegLiver & 1{,}647 & 100 \\
MedSegIVC & 1{,}165 & 40 \\
ColonTumor & 1{,}142 & 228 \\
MedSeg & 662 & 10 \\
\bottomrule
\end{tabular}}
\end{minipage}
\hfill
\begin{minipage}[t]{0.32\linewidth}
\centering
\textbf{MR (30 datasets)}\\[2pt]
\resizebox{\linewidth}{!}{%
\begin{tabular}{lrr}
\toprule
Dataset & Det. & Trk. \\
\midrule
BraTS-T2w & 80{,}532 & 2{,}430 \\
BraTS-T1c & 80{,}153 & 2{,}430 \\
BraTS-T2f & 79{,}959 & 2{,}430 \\
BraTS-T1n & 79{,}735 & 2{,}430 \\
LiverTumor-LLD & 62{,}687 & 7{,}205 \\
TotalSeg & 41{,}597 & 454 \\
Spider-Vertebrae & 21{,}537 & 806 \\
HVSMR & 16{,}509 & 240 \\
Spider-IVD & 14{,}255 & 806 \\
AMOS & 9{,}469 & 108 \\
Spider-Spine & 8{,}904 & 806 \\
HNTS-MRG-HeadTumor & 8{,}234 & 522 \\
TopCoW24 & 7{,}688 & 250 \\
ProstateT2 & 5{,}149 & 772 \\
ISLES-ADC & 3{,}364 & 424 \\
ISLES-DWI & 3{,}359 & 424 \\
ProstateADC & 3{,}287 & 514 \\
IBD & 2{,}987 & 228 \\
WMH-T1 & 2{,}896 & 306 \\
WMH-FLAIR & 2{,}837 & 306 \\
Heart-ACDC & 2{,}384 & 540 \\
crossMoDA-Tumor-Cochlea & 2{,}220 & 410 \\
Spine2014 & 2{,}169 & 344 \\
LeftAtrium & 1{,}201 & 36 \\
SegThy & 1{,}105 & 28 \\
RESECT & 744 & 46 \\
CHAOS-T1 & 437 & 36 \\
CHAOS-T2 & 420 & 36 \\
QIN-PROSTATE-Lesion & 179 & 118 \\
CervicalCancer & 56 & 14 \\
\bottomrule
\end{tabular}}
\end{minipage}
\hfill
\begin{minipage}[t]{0.32\linewidth}
\centering
\textbf{Microscopy / US / PET}\\[2pt]
\resizebox{\linewidth}{!}{%
\begin{tabular}{lrr}
\toprule
Dataset & Det. & Trk. \\
\midrule
\multicolumn{3}{l}{\emph{Microscopy (11)}} \\
MUCIC-HL60 & 10{,}127 & 240 \\
SELMA3D-vessel & 5{,}145 & 168 \\
nucmm & 3{,}136 & 98 \\
SELMA3D-ADplaques & 2{,}335 & 60 \\
NIS3D & 1{,}803 & 12 \\
SELMA3D-nucleus & 1{,}754 & 22 \\
SELMA3D-neural-activity & 1{,}351 & 36 \\
urocell-Endolysosome & 1{,}280 & 10 \\
urocell-Mitochondria & 1{,}280 & 10 \\
AxonEM & 894 & 36 \\
cremi & 373 & 6 \\
\midrule
\multicolumn{3}{l}{\emph{Ultrasound (4)}} \\
US-Low-limb-Leg & 40{,}006 & 64 \\
US-RESECT & 28{,}977 & 316 \\
US-Cardiac & 16{,}364 & 1{,}800 \\
US-SegThy & 12{,}733 & 64 \\
\midrule
\multicolumn{3}{l}{\emph{PET (1)}} \\
autoPET & 115{,}223 & 1{,}246 \\
\bottomrule
\end{tabular}}
\end{minipage}
\end{table*}

\paragraph{Observations.}
The training pool is heavily long-tailed at the dataset level: a single CT dataset (AbdomenAtlas) accounts for $1.96$M detector images (45.6\% of total), and many sources contribute fewer than $5{,}000$ detector images each. Modality coverage is similarly imbalanced: PET has a single source dataset (autoPET~\citep{gatidis2022autopet}), which annotates lesions only, while microscopy aggregates 11 small datasets. This long tail at both the dataset and modality level is the primary motivation for our modality-balanced volume caps (Section~\ref{sec:method-prompt}) and volume-level repeat factor sampling (Section~\ref{sec:method-rfs}).

\subsection{Rare-Class Subset (31 Classes)}
\label{app:rare}

$\Delta_\mathrm{rare}$ in Tables~\ref{tab:detector-ablation} and~\ref{tab:rfs-threshold} is computed on 31 CT and MR classes (Table~\ref{tab:rare}). We selected them from training-set statistics before the sampling experiments, choosing classes with few annotated slices, few source volumes, or small targets such as tumors and lesions.

\begin{table*}[tp]
\caption{\textbf{Rare-class subset.} The 31 CT and MR classes used for $\Delta_\mathrm{rare}$.}
\label{tab:rare}
\centering
\small
\begin{tabular}{@{}p{0.38\linewidth}cp{0.53\linewidth}@{}}
\toprule
Category & $N$ & Classes \\
\midrule
CT head-and-neck organs at risk (HaN-Seg) & 18 & Oral cavity, lips, buccal mucosa, cricopharyngeal inlet, larynx-glottis, arytenoids, left/right submandibular gland, left/right anterior eyeball, left/right cochlea, optic chiasm, pituitary gland, left/right lacrimal gland, left/right optic nerve \\
CT tumors and lesions & 5 & Colon cancer primaries, pancreas tumors, kidney lesions, lung lesions, lymph node \\
MR brain tumor subregions (BraTS) & 3 & Non-enhancing tumor core, resection cavity, enhancing tissue \\
MR small structures and rare tumors & 5 & Left atrium, intra- and extra-meatal schwannoma (crossMoDA), cervical cancer tumor, prostate lesion \\
\bottomrule
\end{tabular}
\end{table*}

\section{Evaluation Protocol}
\label{app:evaluation-details}

The official 3D validation set is not used for checkpoint selection.

\paragraph{Detector ablation protocol.}
Table~\ref{tab:detector-ablation} uses 4-epoch detector runs on the held-out 2D diagnostic split from the 10\% training coreset. Plain detector fine-tuning uses a uniform per-volume cap ($K=10$), and the first four rows add components cumulatively. Capped and oversampled RFS are alternative continuations from the modality-prefix row; the final row adds negative-slice capping to oversampled RFS. The volume RFS rows use the modality-agnostic algorithm in Sec.~\ref{app:rfs-algorithm}, enabled only for CT and MR volume groups in our final recipe. $\Delta_\mathrm{rare}$ is computed on the $N=31$ rare-class subset relative to the modality-prefix row. The starting weights, training pool, and epoch count are shared. Sampling changes the number of slices seen and the compute used.

\paragraph{Baseline execution.}
For BiomedParse-V, SAT, and CAT, we score the per-volume prediction outputs released by the challenge organizers. ESICA values are taken from its paper, which reports the same metrics on the official validation set~\citep{xin2026esica}; its CAT, SAT, and Text3DSAM entries match ours, which supports a common scoring pipeline. Other text-prompted baselines in Table~\ref{tab:main} were run by us on the same official 3D validation set. For VoxTell, Text3DSAM, and Medal-S, we use the authors' public inference code and released checkpoints, adapting class prompts and output formats to the official evaluator. For SAM3-family rows, including base SAM3, MedSAM3, and Medical SAM3-2D, we use a detector--tracker 3D evaluation setup. The MedSAM3 and Medical SAM3-2D baselines combine their released detector weights with the base SAM3 tracker. Medical SAM3-3D instead uses its released 3D checkpoint, in which both the detector and the tracker are trained on medical data. For a fair comparison, these baselines use the same modality-prefixed prompts and density-triggered patch splitting as \ours{}, which SAM3 needs on MedSegFM. The prefix separates classes that share a name across modalities, and the split handles slices with more instances than SAM3's 200 detector queries.

Detector-side thresholds and NMS follow each SAM3-based row's own defaults: official SAM3 defaults for the SAM3 baseline row and our models, and released repository defaults for MedSAM3 and Medical SAM3-2D. When a base SAM3 tracker is attached for 3D evaluation, tracker-side thresholds and mask/track merging use official SAM3 defaults.

\paragraph{Training data of baselines.}
SAM3 has no MedSegFM adaptation in the baseline row. MedSAM3, Medical SAM3-2D and -3D, and VoxTell use their released checkpoints, trained on 4, 33, and 158 medical datasets, respectively. Text3DSAM, ESICA, CAT, SAT, Medal-S, and BiomedParse-V are all adapted on MedSegFM, the same pool used for \ours{}; Text3DSAM, ESICA, and CAT use no further medical data, SAT and Medal-S additionally use SAT-DS upstream, and BiomedParse-V additionally uses closed medical pretraining data. \ours{} uses the released general-vision SAM3 initialization and MedSegFM for medical adaptation. These heterogeneous histories are part of final-system comparisons, not matched-data tests of alternative backbones. The fine-tuning GPU-hours of Text3DSAM~\citep{xin2025text3dsam}, Medal-S~\citep{shi2025medals}, and BiomedParse-V~\citep{zhao2025biomedparsev} in Figure~\ref{fig:cost} are those reported by their authors, converted to A100 GPU-hours when other GPUs were used, and exclude upstream pretraining.

\subsection{External Datasets and Metrics}
\label{app:external-protocol}

Table~\ref{tab:external} reports each external dataset separately. All three datasets use a 2\,mm NSD tolerance for every model.
None of the three datasets is a named source in our MedSegFM training pool. 
Checkpoints and prompt mappings are fixed before evaluation, with no target-dataset fine-tuning. \ours{}, the SAM3-family baselines, and Medal-S receive a modality word followed by the canonical class name, as in Section~\ref{sec:method-prompt}; BiomedParse-V and Text3DSAM receive the class name alone. On QUADRA-HC, \ours{} and the SAM3-family baselines receive the organ name without a modality word (Sec.~\ref{app:pet-perorgan}), while Medal-S, which requires a modality, receives \texttt{PET} followed by the organ name. In Table~\ref{tab:external}, SAM3 is the released checkpoint without medical training. All SAM3-family rows use the detector--tracker setup of Table~\ref{tab:main}, in which every slice is a video frame and, as for \oursT{}, inference starts at the center slice and propagates toward both ends with the official thresholds.

\paragraph{RAOS-Real CT.}
RAOS-Real extends WORD with challenging abdominal scans~\citep{luo2024raos,luo2022word}. A part of RAOS is derived from WORD, which is also a public source of AbdomenAtlas in MedSegFM~\citep{li2024abdomenatlas}; we therefore evaluate the 93 cases that do not overlap with WORD. We score 12 organs (liver, left and right kidneys, spleen, bladder, stomach, pancreas, esophagus, intestine, colon, gallbladder, and duodenum), averaging the per-organ means equally. The number of cases with a given organ ranges from 57 to 93 (gallbladder 57, right kidney 82, left kidney 90, esophagus 91, and 93 for the other organs). Table~\ref{tab:external} uses the W400/L40 soft-tissue window of MedSegFM CT, which MedSAM also uses~\citep{ma2024medsam}. Table~\ref{tab:raos-conversions} adds two conversions of the same cases. The first is the clipping range of the RAOS authors' nnU-Net, $[-951, 765]$\,HU, mapped linearly to 8 bits. nnU-Net derives this range from the 0.5 and 99.5 percentiles of foreground intensities in its training set and then applies z-score normalization~\citep{isensee2021nnunet}; on the clipped range, the linear 8-bit mapping differs from the z-score only by an affine rescaling and 8-bit quantization. The second is a per-volume 0.5--99.5 percentile stretch, the rule MedSAM applies to non-CT modalities~\citep{ma2024medsam}, which modality-agnostic pipelines also apply to CT.

\paragraph{LiQA MR liver.}
We evaluate on 30 annotated hepatobiliary-phase MR volumes from the public LiQA training release~\citep{liu2025liqa}, using them as an external test set. Prompts follow the rule above (\texttt{MR Liver} or \texttt{Liver}). Dice and NSD are averaged over the 30 liver volumes.

\paragraph{QUADRA-HC PET.}
The QUADRA healthy-control (QUADRA-HC) dataset contains whole-body [$^{18}$F]FDG-PET/CT scans from 48 healthy subjects~\citep{gutschmayer2025quadra}. We use the PET images from both test and retest sessions in the public release~\citep{muv2025quadra}, giving 96 PET volumes. We evaluate liver, left kidney, right kidney, and urinary bladder, averaging the four organ means equally. All models receive the same 8-bit input, converted slice by slice with a 0.5--99.5 percentile stretch. Each subject contributes both sessions for every organ, so subject-equal and class-equal means coincide in this balanced evaluation. Reference masks are automatic MOOSE outputs~\citep{sundar2022moose} generated on CT and transferred to the PET grid. We use the provided masks as released and treat this evaluation as exploratory.

\section{External Transfer and Robustness Analyses}
\label{app:external-analyses}

\subsection{QUADRA-HC PET Analysis}
\label{app:pet-perorgan}
\paragraph{Modality word in the prompt.}
Changing only the modality word in the prompt of \oursD{} on the same PET input shows where the organ masks come from. With the word PET, Dice falls from 45.3 to 28.5: PET appears in training only with lesion labels, and the word steers the model away from organs. With CT the result is nearly unchanged (43.8), and with MR it is highest (54.2). The model thus applies organ concepts learned on CT and MR to PET images. Table~\ref{tab:external} uses the prompt without a modality word, a choice that follows from the training label inventory alone; the MR variant was identified on the test data and is reported for analysis only.

\paragraph{Feature protocol.}
For SAM3 and its medical adaptations, including \oursD{}, we use the $72\times72$ output level (stride 14, 256 channels) of the image encoder's FPN neck, which precedes text conditioning and therefore does not depend on the prompt. For BiomedParse-V and Medal-S we use the pixel-decoder mask features and the pixel embeddings, respectively. Images are encoded at SAM3's default $1008\times1008$ input, which differs from the $504\times504$ input that \oursD{} uses for inference. An organ instance is represented by the mean of the image tokens that lie at least 50\% inside its ground-truth mask, on slices where the organ covers at least 300 pixels. Vectors are standardized per dimension with the mean and standard deviation of the reference instances, L2-normalized, and compared by cosine similarity; a PET instance counts as aligned when its nearest reference instance is the same organ. With MedSegFM CT and MR (54 cases) as the reference, \oursD{} aligns 94.6\% of 260 QUADRA-HC PET instances from 24 subjects (case-bootstrap 95\% interval [91.5, 97.3]; chance 23.1\%). The t-SNE in Figure~\ref{fig:modality-tsne} (perplexity 30, cosine distance, PCA initialization) is for visualization only.

\paragraph{Organ feature alignment across models.}
Table~\ref{tab:align} applies the same protocol to six models, with RAOS-Real CT (W400/L40, 31 cases, eight organs) as the reference and the same 260 PET instances of the liver, kidneys, and bladder. \oursD{} has the highest rate, on par with Medal-S, and keeps it under the nnU-Net and percentile conversions of the CT side (85.0\% and 86.2\%), whereas Medal-S falls to 65.4\% and 70.8\%. Medal-S thus aligns PET organs, yet it predicts almost nothing on them (4.3 Dice): its parser requires a modality word, so it receives the PET condition, which training ties to lesions, and its highest probabilities, although mostly on the correct organ, stay below 0.5. \oursD{} shows the same effect when the word PET is added to its prompt.
\begin{table}[htbp]
\caption{\textbf{Organ feature alignment between external CT and PET.} Percentage of QUADRA-HC PET organ instances whose nearest RAOS-Real CT instance (W400/L40) is the same organ, with left and right kidney counted as one organ; chance is 22.3\%. Case-bootstrap 95\% intervals.}
\label{tab:align}
\centering
\small
\begin{tabular}{@{}lcc@{}}
\toprule
Model & Same organ (\%) & 95\% interval \\
\midrule
SAM3 & 48.5 & [43.2, 53.5] \\
Medical SAM3-2D & 59.2 & [53.3, 64.6] \\
MedSAM3 & 33.5 & [29.2, 37.8] \\
Medal-S & 84.6 & [80.4, 88.8] \\
BiomedParse-V & 27.3 & [23.4, 31.5] \\
\midrule
\oursD{} & \textbf{86.5} & [81.2, 91.4] \\
\bottomrule
\end{tabular}
\end{table}

\subsection{CT Window Sweep}
\label{app:feature-analysis}
Table~\ref{tab:window-sweep} gives the window-sweep results of Section~\ref{sec:analysis}.
\begin{table*}[tp]
\caption{\textbf{Wider CT window on in-distribution volumes.} DSC (\%) on 36 MedSegFM validation CT volumes whose 8-bit input is re-windowed from the stored W400/L40 to wider windows at the same level; soft-tissue contrast is $\times$1, 0.75, 0.5 and 0.25. $\Delta$: W1600 minus W400 with a paired 95\% interval.}
\label{tab:window-sweep}
\centering
\small
\setlength{\tabcolsep}{4pt}
\begin{tabular}{@{}lccccc@{}}
\toprule
Model & W400 & W533 & W800 & W1600 & $\Delta$ \\
\midrule
Text3DSAM & 69.93 & 68.60 & 63.40 & 46.52 & $-$23.41 [$-$26.82, $-$19.86] \\
Medal-S & 82.01 & 81.67 & 74.47 & 60.66 & $-$21.35 [$-$24.69, $-$17.92] \\
BiomedParse-V & 85.59 & 85.45 & 84.89 & 79.72 & $-$5.87 [$-$8.19, $-$4.15] \\
\midrule
\oursD{} & 80.56 & 80.38 & 80.09 & 78.77 & $-$1.79 [$-$2.27, $-$1.36] \\
\bottomrule
\end{tabular}
\end{table*}

\section{Additional MedSegFM Results}
\label{app:additional-quantitative}
\subsection{CT and MR Tumor and Lesion Analysis}
\label{app:tumor-lesion}
Table~\ref{tab:tumor-perclass} extends Table~\ref{tab:tumor-main} with SAT, CAT, and the number of annotated volumes per class. Performance remains uneven across classes: neither inference mode detects MR prostate lesions, and the generic CT Lesion class remains difficult for all models.
\begin{table*}[tp]
\caption{\textbf{CT and MR tumor and lesion classes.} Instance F1 (\%) for all 11 tumor and lesion classes, comprising 293 annotation-volume pairs. $n$ is the number of annotated volumes per class; the last row is an unweighted class average. Bold marks the highest value in each row.}
\label{tab:tumor-perclass}
\centering
\small
\setlength{\tabcolsep}{4pt}
\renewcommand{\arraystretch}{1.15}
\begin{tabular*}{\linewidth}{@{\extracolsep{\fill}}lr*{7}{c}@{}}
\toprule
Class & $n$ & Text3DSAM & SAT & CAT & Medal-S & BiomedParse-V & \oursD{} & \oursT{} \\
\midrule
\multicolumn{9}{@{}l}{\textit{CT}} \\
Adrenocortical carcinoma & 4 & 25.0 & 3.2 & 19.8 & 58.3 & 58.3 & 62.5 & \textbf{100.0} \\
Colon cancer primaries & 12 & 12.5 & 12.6 & 29.2 & 32.1 & 58.3 & 57.5 & \textbf{65.3} \\
Lung lesions & 16 & 0.0 & 9.4 & 13.4 & 24.0 & 44.8 & 36.5 & \textbf{45.7} \\
Head-neck cancer & 24 & 62.5 & 14.2 & 89.6 & 86.1 & \textbf{100.0} & 87.8 & 80.6 \\
Lymph node & 27 & 6.8 & 14.3 & 17.8 & \textbf{38.0} & 26.0 & 12.2 & 22.4 \\
Pancreas tumors & 34 & 6.9 & 0.0 & 13.7 & 39.9 & \textbf{58.3} & 37.3 & 54.9 \\
Lesion & 45 & 0.5 & 0.7 & 8.3 & \textbf{9.4} & 7.8 & 6.7 & 6.9 \\
Liver tumors & 48 & 12.5 & 0.7 & 40.1 & 44.6 & 59.4 & 63.7 & \textbf{70.8} \\
Kidney lesions & 48 & 7.3 & 7.7 & 39.5 & 56.5 & \textbf{76.7} & 63.2 & 72.3 \\
\midrule
\multicolumn{9}{@{}l}{\textit{MR}} \\
Prostate lesion & 6 & 0.0 & 0.0 & 0.0 & 0.0 & \textbf{11.1} & 0.0 & 0.0 \\
GTVp and GTVn tumor & 29 & 7.1 & 22.1 & 38.1 & 44.8 & 47.8 & 35.7 & \textbf{61.9} \\
\midrule
Class average & & 12.8 & 7.7 & 28.1 & 39.4 & 49.9 & 42.1 & \textbf{52.8} \\
\bottomrule
\end{tabular*}
\end{table*}

\subsection{Inference Runtime}
\label{app:efficiency}
Table~\ref{tab:latency} reports timing on a single A100 GPU, with models run one at a time after warm-up. The sample comprises 28 stratified volumes: 12 semantic and 16 instance volumes. Entries are median seconds per volume within each subset. For Medal-S semantic segmentation, one prompt per case is timed and the full-prompt cost is estimated by linear scaling; its instance times and the other four models' times are measured directly.

\oursD{} is faster than BiomedParse-V on these samples, while Text3DSAM is faster still. Tracker initialization and propagation increase the runtime of \oursT{}. The \oursT{} time is for the axial pass; cross-view label voting adds a coronal and a sagittal pass (Sec.~\ref{app:voting}). Figure~\ref{fig:cost} summarizes fine-tuning cost and inference time.
\begin{table}[htbp]
\caption{\textbf{Inference latency on stratified MedSegFM volumes.} Median seconds per volume on a single A100 GPU. Semantic and instance columns use different subsets of 12 and 16 volumes. Medal-S semantic runtime is linearly estimated from one timed prompt per case.}
\label{tab:latency}
\centering
\small
\setlength{\tabcolsep}{5pt}
\renewcommand{\arraystretch}{1.1}
\begin{tabular*}{\linewidth}{@{\extracolsep{\fill}}lrr@{}}
\toprule
Model & Semantic s/volume & Instance s/volume \\
\midrule
Text3DSAM & 1.140 & 0.317 \\
BiomedParse-V & 10.191 & 1.654 \\
Medal-S & 233.651 & 54.219 \\
\oursD{} & 1.449 & 1.066 \\
\oursT{} & 30.267 & 7.722 \\
\bottomrule
\end{tabular*}
\end{table}

\subsection{Tracker Clip Length and Volume-to-Video Adaptation}
\label{app:tracker-ablation}
Table~\ref{tab:clip-length-ablation} reports semantic and instance metrics for the clip-length study. Under random-stride sampling, eight-slice clips improve CT instance metrics and PET and microscopy propagation, while MR instance F1 is lower than with four slices. The volume-to-video adaptation improves all four modality-level F1 and DSC-TP columns relative to the eight-slice random-stride baseline. No configuration in this table uses cross-view label voting.
\begin{table*}[tp]
\caption{\textbf{Tracker clip length and volume-to-video adaptation ablation.} Values are in \% on the official 3D validation set. Default: SAM3's random-stride clips with 4 or 8 slices. Ours: volume-to-video adaptation with adjacent slices, center-to-periphery ordering, and masked short-clip padding. Semantic DSC and NSD use label-order class-mask assembly for all rows.}
\label{tab:clip-length-ablation}
\centering
\scriptsize
\setlength{\tabcolsep}{3.0pt}
\renewcommand{\arraystretch}{1.15}
\resizebox{\linewidth}{!}{%
\begin{tabular}{l l cccc cccc cc cc cc}
\toprule
& & \multicolumn{4}{c}{\textbf{CT}} & \multicolumn{4}{c}{\textbf{MR}} & \multicolumn{2}{c}{\textbf{US}} & \multicolumn{2}{c}{\textbf{PET}} & \multicolumn{2}{c}{\textbf{Micro}} \\
\cmidrule(lr){3-6}\cmidrule(lr){7-10}\cmidrule(lr){11-12}\cmidrule(lr){13-14}\cmidrule(lr){15-16}
Clip & Sampling & DSC & NSD & F1 & \makecell{DSC-\\TP} & DSC & NSD & F1 & \makecell{DSC-\\TP} & DSC & NSD & F1 & \makecell{DSC-\\TP} & F1 & \makecell{DSC-\\TP} \\
\midrule
4 slices & Default & 61.63 & 63.76 & 47.40 & 49.92 & 61.40 & 69.32 & 41.55 & 49.96 & 88.78 & 89.40 & 14.76 & 33.03 & 14.04 & 47.32 \\
8 slices & Default & \textbf{62.30} & \textbf{63.80} & 48.45 & 51.92 & 60.00 & 68.56 & 32.97 & 54.35 & \textbf{89.12} & \textbf{89.76} & 18.72 & 59.83 & 16.99 & 66.75 \\
8 slices & Ours & 61.20 & 63.72 & \textbf{51.59} & \textbf{55.03} & \textbf{61.71} & \textbf{69.54} & \textbf{57.38} & \textbf{71.77} & 89.00 & 89.74 & \textbf{25.26} & \textbf{63.32} & \textbf{26.07} & \textbf{70.02} \\
\bottomrule
\end{tabular}
}

\vspace{10pt}
\caption{\textbf{Our text-prompted multi-modality model vs.\ nnU-Net per-modality specialists.} Values are in \%. Our semantic DSC and NSD use confidence-based assembly, and \oursT{} applies cross-view label voting on CT and MR, as in Table~\ref{tab:main}. nnU-Net is trained as five separate models, one per modality, on the official 10\% coreset; \ours{} is a single text-prompted system trained jointly across modalities.}
\label{tab:nnunet}
\scriptsize
\setlength{\tabcolsep}{3.0pt}
\renewcommand{\arraystretch}{1.15}
\resizebox{\linewidth}{!}{%
\begin{tabular}{l cccc cccc cc cc cc}
\toprule
& \multicolumn{4}{c}{\textbf{CT}} & \multicolumn{4}{c}{\textbf{MR}} & \multicolumn{2}{c}{\textbf{US}} & \multicolumn{2}{c}{\textbf{PET}} & \multicolumn{2}{c}{\textbf{Micro}} \\
\cmidrule(lr){2-5}\cmidrule(lr){6-9}\cmidrule(lr){10-11}\cmidrule(lr){12-13}\cmidrule(lr){14-15}
Model & F1 & \makecell{DSC-\\TP} & DSC & NSD & F1 & \makecell{DSC-\\TP} & DSC & NSD & DSC & NSD & F1 & \makecell{DSC-\\TP} & F1 & \makecell{DSC-\\TP} \\
\midrule
nnU-Net~\citep{isensee2021nnunet} & 14.86 & 19.70 & 30.07 & 29.73 & 12.73 & 29.61 & 57.85 & 64.69 & 90.11 & 90.15 & \textbf{38.85} & \textbf{75.58} & 22.86 & 73.08 \\
\midrule
\oursD{} (Ours) & 45.48 & 54.27 & \textbf{77.69} & \textbf{74.71} & 56.62 & \textbf{76.03} & \textbf{65.46} & \textbf{74.69} & \textbf{90.12} & \textbf{91.21} & 30.99 & 74.26 & \textbf{28.84} & \textbf{75.53} \\
\oursT{} (Ours) & \textbf{51.59} & \textbf{55.03} & 70.02 & 70.51 & \textbf{57.38} & 71.77 & 60.88 & 69.16 & 89.23 & 89.84 & 25.26 & 63.32 & 26.07 & 70.02 \\
\bottomrule
\end{tabular}}
\end{table*}

\subsection{nnU-Net Per-Modality Specialist Accuracy}
\label{app:nnunet}
Table~\ref{tab:nnunet} compares both \ours{} variants with nnU-Net v2~\citep{isensee2021nnunet}, trained as five per-modality specialists with a fixed label space on the official MedSegFM 10\% coreset, whereas \ours{} uses the full training pool. nnU-Net matches our ultrasound Dice and exceeds both \ours{} variants on PET instance F1 and DSC-TP.

\subsection{Spatial-Prompted Baselines}
\label{app:spatial}
Spatial-prompted models receive oracle bounding boxes, providing localization for segmentation. Table~\ref{tab:spatial} reports the MedSAM and MedSAM2 results for this localization-assisted setting, separately from the text-only comparison in Table~\ref{tab:main}.
\begin{table}[htbp]
\caption{\textbf{Spatial-prompted baseline models on MedSegFM.} MedSAM and MedSAM2 receive oracle bounding boxes, which give the location and number of target instances, so their instance F1 and DSC-TP are not comparable with those of text-prompted models. Values are in \%.}
\label{tab:spatial}
\centering
\small
\setlength{\tabcolsep}{4pt}
\renewcommand{\arraystretch}{1.12}
\begin{tabular*}{\linewidth}{@{\extracolsep{\fill}}llrrrr@{}}
\toprule
Modality & Model & DSC & NSD & Instance F1 & DSC-TP \\
\midrule
CT & MedSAM & 75.96 & 75.97 & 81.65 & 80.50 \\
& MedSAM2 & 61.18 & 64.28 & 77.02 & 78.59 \\
MR & MedSAM & 64.39 & 78.01 & 37.32 & 51.01 \\
& MedSAM2 & 51.65 & 63.22 & 39.35 & 57.43 \\
Ultrasound & MedSAM & 47.96 & 51.08 & -- & -- \\
& MedSAM2 & 88.79 & 87.45 & -- & -- \\
PET & MedSAM & -- & -- & 31.88 & 73.64 \\
& MedSAM2 & -- & -- & 60.40 & 80.17 \\
Microscopy & MedSAM & -- & -- & 21.64 & 37.37 \\
& MedSAM2 & -- & -- & 46.77 & 75.64 \\
\bottomrule
\end{tabular*}
\end{table}

\section{Additional Qualitative Results}
\label{app:additional-qualitative}
\begin{figure*}[htbp]
\centering
{\newcommand{\qualpdf}[1]{\multicolumn{10}{@{}l@{}}{\raisebox{-0.5\height}{\includegraphics[width=0.91\linewidth]{#1}}}}
\fontsize{7.5}{9.0}\selectfont
\setlength{\tabcolsep}{1.0pt}
\renewcommand{\arraystretch}{1.03}
\begin{tabular}{@{}>{\raggedright\arraybackslash}m{\dimexpr0.09\linewidth-2\tabcolsep\relax}*{10}{>{\centering\arraybackslash}p{\dimexpr0.091\linewidth-2\tabcolsep\relax}}@{}}
\toprule
Prompt & Input & GT & SAM3 & \makecell{Medical\\SAM3-2D} & MedSAM3 & CAT & SAT & Medal-S & \makecell{Biomed\\Parse-V} & \makecell{Dr.\\SAM3-T} \\
\midrule
\textit{CT}\newline Pancreas\newline tumors & \qualpdf{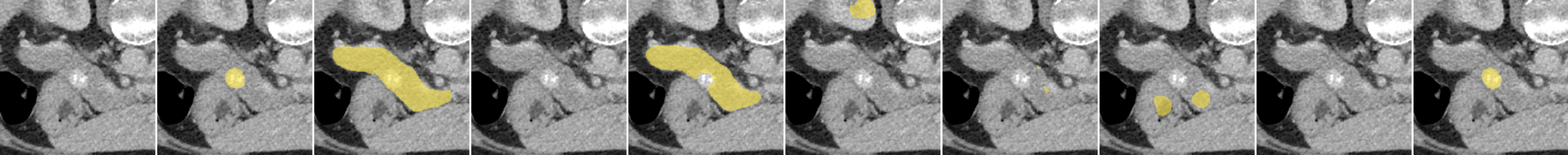} \\
\textit{MR}\newline Prostate & \qualpdf{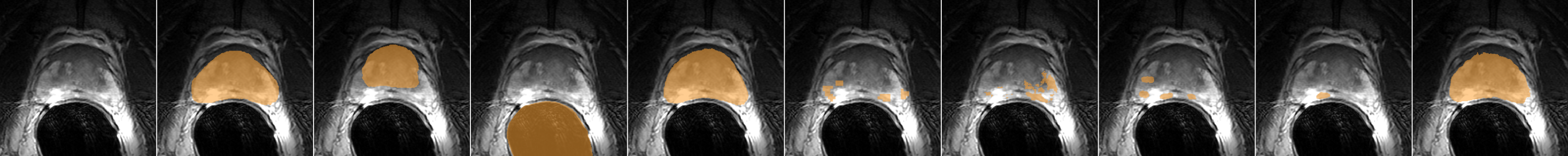} \\
\textit{Microscopy}\newline Vessel & \qualpdf{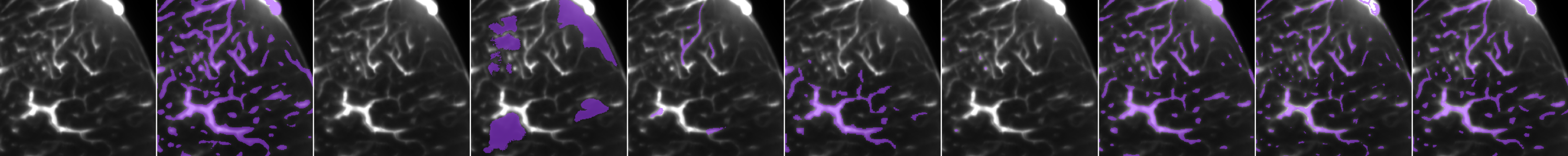} \\
\textit{PET}\newline Lesion & \qualpdf{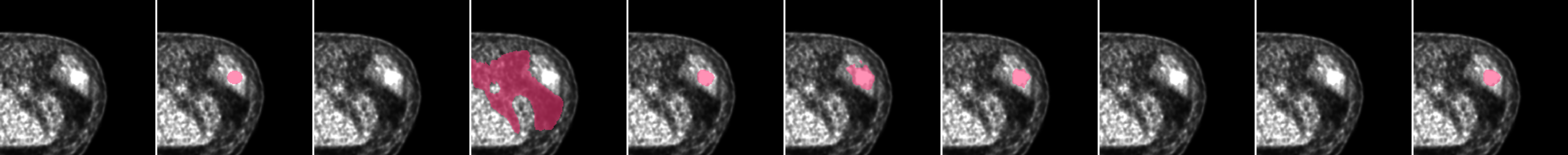} \\
\textit{Ultrasound}\newline Left atrium & \qualpdf{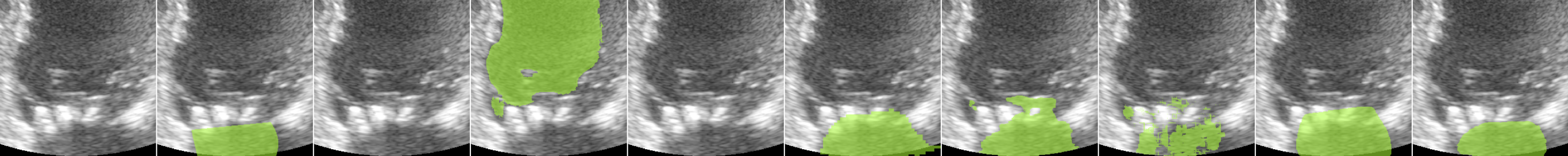} \\
\bottomrule
\end{tabular}
}
\caption{\textbf{Qualitative segmentation comparisons on MedSegFM.} Five rows show class-name prompts on internal validation examples, with the input, ground truth, baseline predictions, and \oursT{}. Additional examples appear in Figures~\ref{fig:additional-qualitative-voxtell-text3dsam} and~\ref{fig:additional-qualitative}.}
\label{fig:qualitative}
\end{figure*}

\begin{figure*}[tp]
\centering
\includegraphics[width=\linewidth]{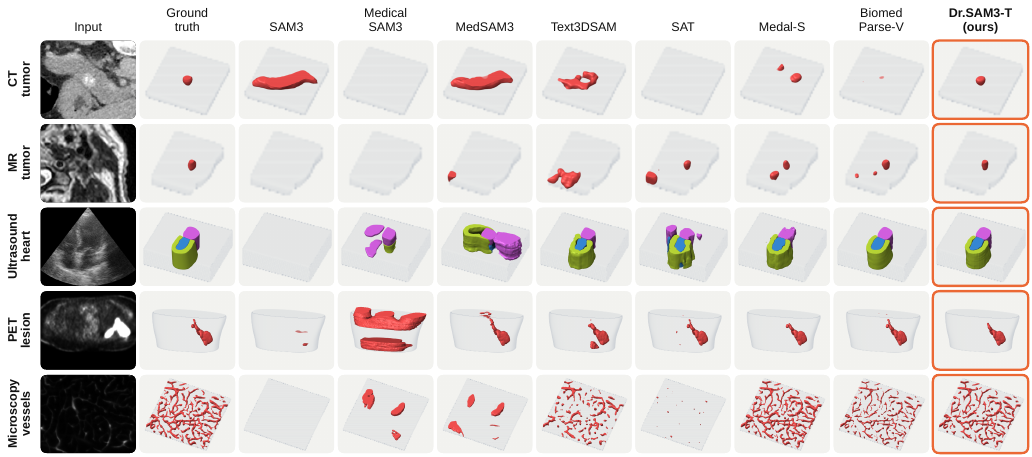}
\caption{\textbf{3D qualitative comparisons on MedSegFM validation.} One case per modality: a CT pancreas tumor, an MR head-and-neck tumor, cardiac ultrasound (a 2D+t sequence, time along the depth axis), a PET lesion, and light-sheet microscopy vessels. Panels are 3D views of the predicted masks; the CT and MR rows show a block around the target.}
\label{fig:qualitative-indist-3d}
\end{figure*}

\begin{figure*}[tp]
\centering
{\newcommand{\appqualpdf}[1]{\multicolumn{10}{@{}l@{}}{\includegraphics[width=\linewidth]{#1}}}
\newcommand{\appqualprompt}[2]{\multicolumn{10}{@{}>{\centering\arraybackslash}p{0.98\linewidth}@{}}{\textit{#1 #2}}}
\newcommand{\appqualhead}[1]{\mbox{#1}}
\fontsize{7.5}{9.0}\selectfont
\setlength{\tabcolsep}{1.0pt}
\renewcommand{\arraystretch}{0.95}
\begin{tabular}{@{}*{10}{>{\centering\arraybackslash}p{\dimexpr0.1\linewidth-2\tabcolsep\relax}}@{}}
\toprule
Input & GT & SAM3 & VoxTell & Text3DSAM & CAT & SAT & Medal-S & \appqualhead{BiomedParse-V} & \appqualhead{Dr.~SAM3-T} \\
\midrule
\appqualpdf{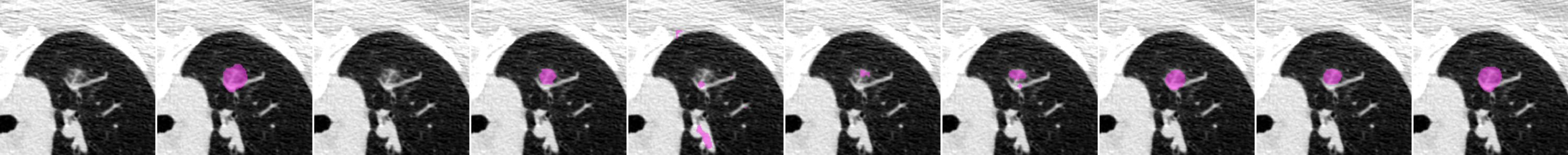} \\
\appqualprompt{CT}{Lung lesions} \\
\appqualpdf{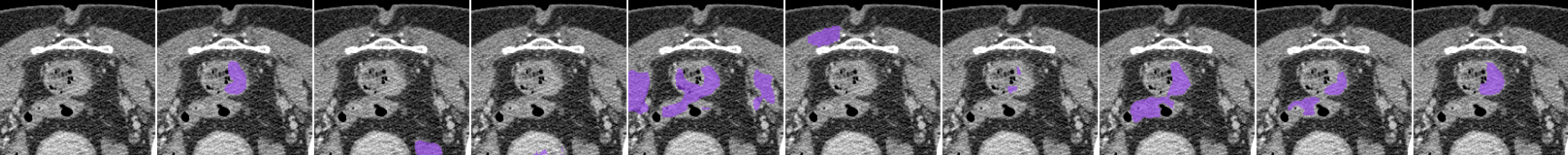} \\
\appqualprompt{CT}{Colon cancer primaries} \\
\appqualpdf{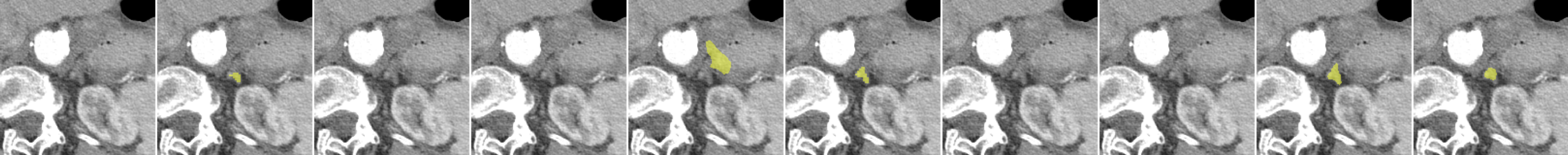} \\
\appqualprompt{CT}{Left adrenal gland} \\
\appqualpdf{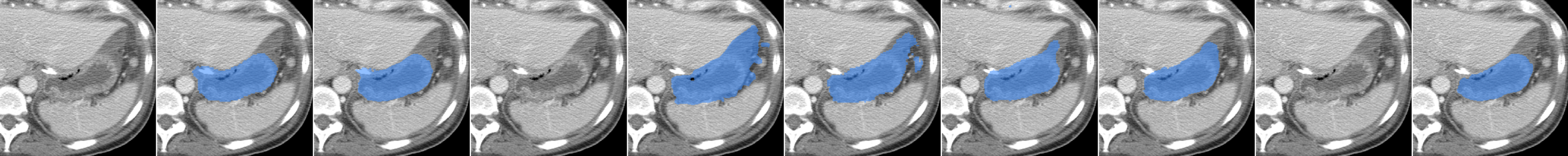} \\
\appqualprompt{CT}{Stomach} \\
\appqualpdf{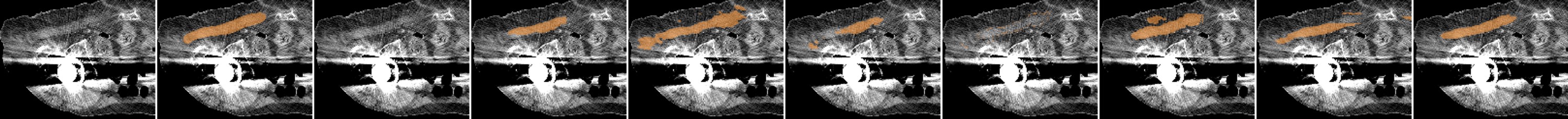} \\
\appqualprompt{CT}{Left gluteus maximus} \\
\appqualpdf{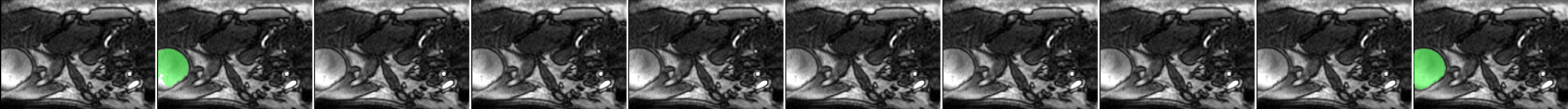} \\
\appqualprompt{MR}{Left humerus} \\
\appqualpdf{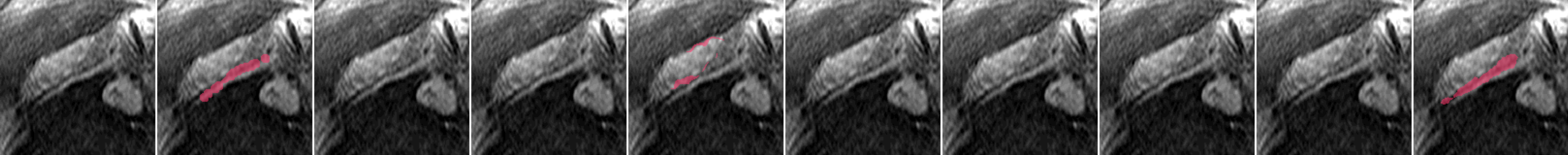} \\
\appqualprompt{MR}{Left hip} \\
\appqualpdf{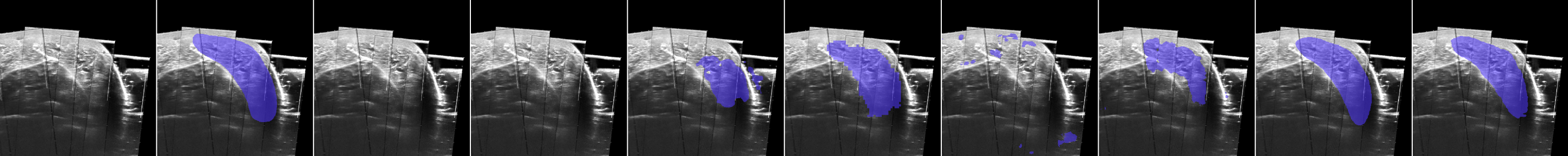} \\
\appqualprompt{Ultrasound}{Gastrocnemius medialis} \\
\appqualpdf{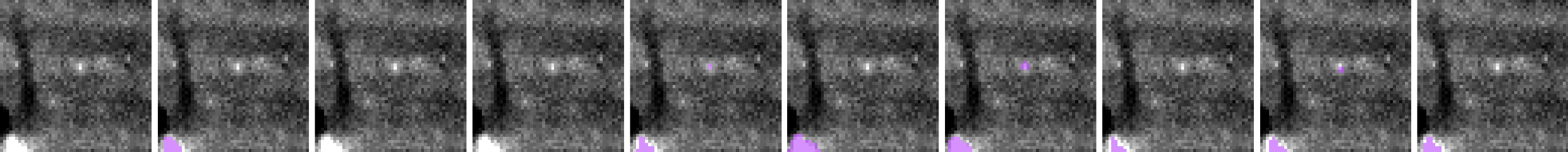} \\
\appqualprompt{Microscopy}{Neural activity} \\
\bottomrule
\end{tabular}
}
\caption{\textbf{Additional qualitative segmentation comparisons extending Figure~\ref{fig:qualitative} with VoxTell and Text3DSAM.} Each row shows one text-prompted example across the input, ground truth, baseline models, and \oursT{}.}
\label{fig:additional-qualitative-voxtell-text3dsam}
\end{figure*}

\begin{figure*}[p]
\centering
{\newcommand{\appqualpdf}[1]{\multicolumn{10}{@{}l@{}}{\includegraphics[width=\linewidth]{#1}}}
\newcommand{\appqualprompt}[2]{\multicolumn{10}{@{}>{\centering\arraybackslash}p{0.98\linewidth}@{}}{\textit{#1 #2}}}
\newcommand{\appqualhead}[1]{\mbox{#1}}
\fontsize{7.5}{9.0}\selectfont
\setlength{\tabcolsep}{1.0pt}
\renewcommand{\arraystretch}{0.95}
\begin{tabular}{@{}*{10}{>{\centering\arraybackslash}p{\dimexpr0.1\linewidth-2\tabcolsep\relax}}@{}}
\toprule
Input & GT & SAM3 & Medical SAM3-2D & MedSAM3 & CAT & SAT & Medal-S & \appqualhead{BiomedParse-V} & \appqualhead{Dr.~SAM3-T} \\
\midrule
\appqualpdf{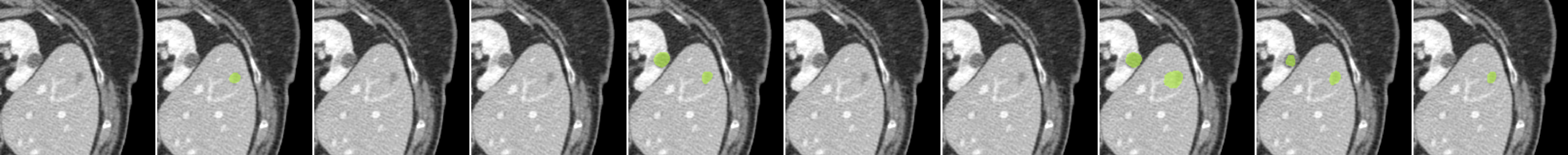} \\
\appqualprompt{CT}{Liver tumors} \\
\appqualpdf{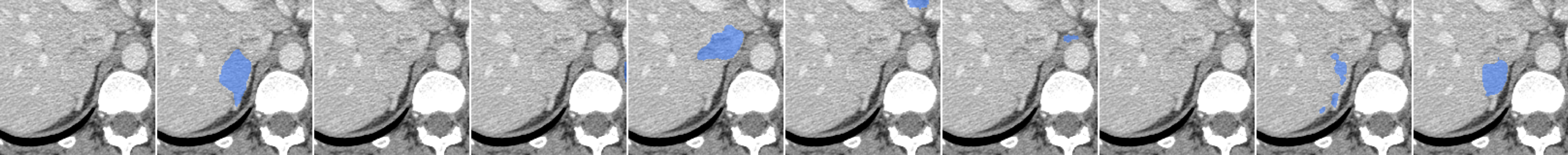} \\
\appqualprompt{CT}{Adrenocortical carcinoma} \\
\appqualpdf{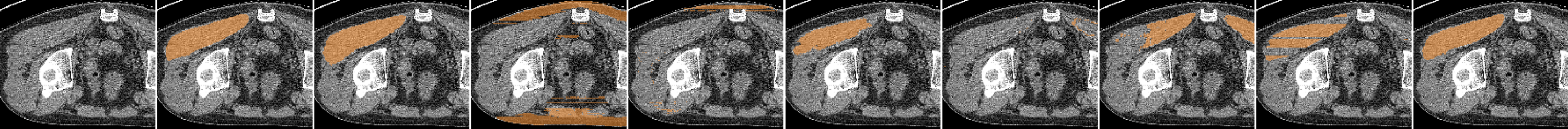} \\
\appqualprompt{CT}{Left gluteus maximus} \\
\appqualpdf{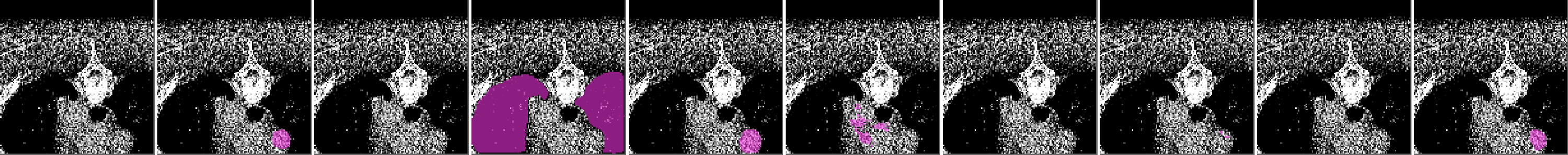} \\
\appqualprompt{CT}{Right brachiocephalic vein} \\
\appqualpdf{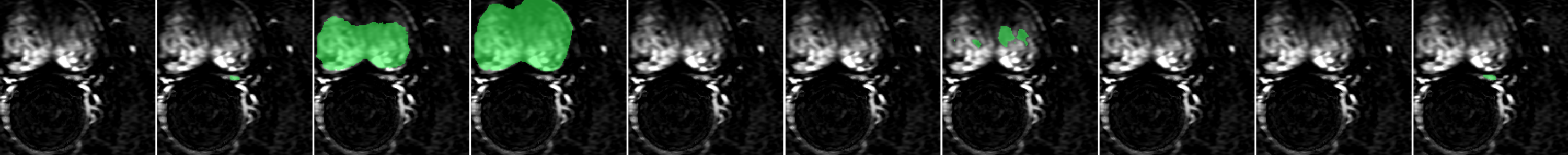} \\
\appqualprompt{MR}{Prostate lesion} \\
\appqualpdf{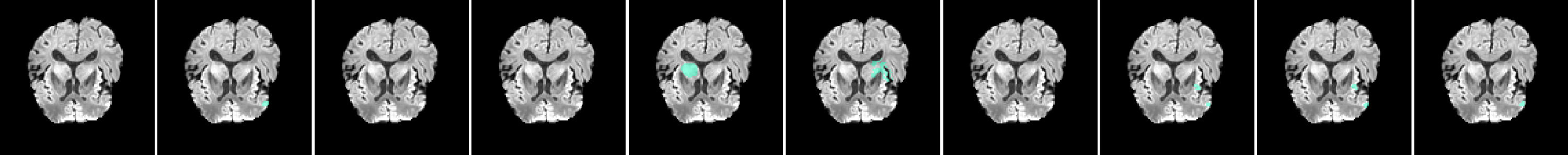} \\
\appqualprompt{MR}{Stroke lesion} \\
\appqualpdf{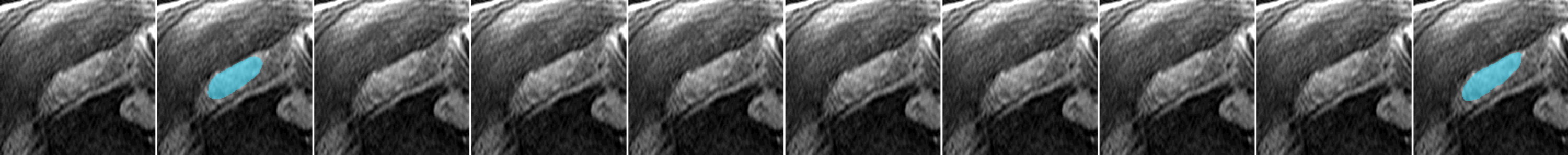} \\
\appqualprompt{MR}{Left gluteus medius} \\
\appqualpdf{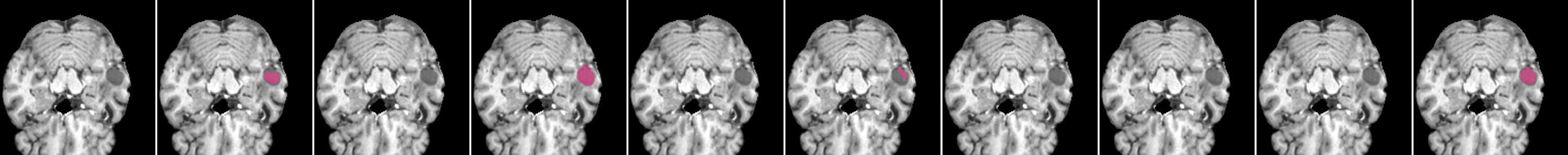} \\
\appqualprompt{MR}{Non-enhancing tumor core} \\
\appqualpdf{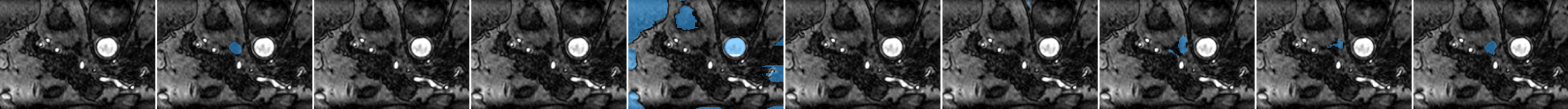} \\
\appqualprompt{MR}{Left adrenal gland} \\
\appqualpdf{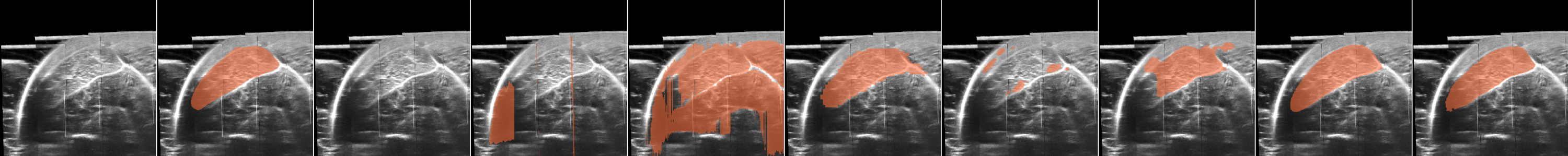} \\
\appqualprompt{Ultrasound}{Gastrocnemius lateralis} \\
\bottomrule
\end{tabular}
}
\caption{\textbf{Additional qualitative segmentation comparisons extending Figure~\ref{fig:qualitative}.} Each row shows one text-prompted example across the input, ground truth, baseline models, and \oursT{}.}
\label{fig:additional-qualitative}
\end{figure*}

Figure~\ref{fig:qualitative} shows representative text-prompted predictions from the internal MedSegFM validation set, and Figure~\ref{fig:qualitative-indist-3d} gives 3D qualitative comparisons on in-distribution cases. Figures~\ref{fig:additional-qualitative-voxtell-text3dsam} and~\ref{fig:additional-qualitative} provide further examples.
\FloatBarrier


\end{document}